\pdfoutput=1

\documentclass[10pt,twocolumn,letterpaper]{article}

\usepackage[pagenumbers]{cvpr} 

\usepackage{microtype}

\definecolor{cvprblue}{rgb}{0.21,0.49,0.74}
\usepackage[pagebackref,breaklinks,colorlinks,allcolors=cvprblue]{hyperref}

\def\confName{CVPR}
\def\confYear{2027}

\title{From Surface to Interior: Articulated Fine-Grained Body Modeling with Decoupled Skin and Skeleton}

\author{
Duojie Chen \quad Junhan Liu \quad Wentao Jiang \quad Zhiyi Yang \quad Jing Zhang\\
School of Computer Science, Wuhan University, Wuhan, China\vspace{-0.8em}
}

\begin{document}
\maketitle
\begin{abstract}

Parametric human body models accurately capture outer body shape, but they lack the internal anatomical detail needed for biomechanics, medical imaging, and robotics. Existing methods either estimate simplified skeletons without individual vertebrae from surface scans, or learn static bone and skin shapes from small medical datasets, failing to represent person-specific spinal variations at the per-vertebra level. To achieve this, we use thousands of paired 3D skin and skeleton meshes from clinical CT scans to train a new, decoupled, 3D model of the human body, SKEL-X, that combines the expressive outer skin of MHR with a fully articulated, per-vertebra skeleton. By learning factorized skeletal spaces with explicit 3D position and orientation controls for each vertebra, SKEL-X enables both fine-grained spinal control and direct supervision for decoupled skin-and-skeleton learning. To obtain large-scale paired 3D skin-and-bone data for training SKEL-X, we propose a new anatomically anchored registration pipeline that reliably fits both the MHR skin and the articulated skeleton to raw CT scans, overcoming practical data issues such as surface sliding along the torso, table-contact flattening when lying down, and incomplete views. Using this pipeline, we build and release AnaForge, a massive public dataset of 4,729 CT-registered skin--skeleton pairs. Trained on AnaForge, SKEL-X reduces vertebral-center error from 5.4 to 3.5 mm over SKEL on 100 held-out scans, removes 11.47 mm of surface sliding, and allows independent editing of outer skin and internal bones for clinical analysis and robotic interaction. As training data, AnaForge also improves robotic ultrasound kidney targeting. The code and model will be made publicly available at \url{https://github.com/MiliLab/SKELX}.
\end{abstract}    
\section{Introduction}
\label{sec:intro}
Parametric human body models are core tools in computer vision and graphics. Learned from thousands of 3D scans, they accurately capture outer body shape and pose across diverse populations \cite{loper2023smpl,pavlakos2019expressive,osman2020star,xu2020ghum,park2025atlas,ferguson2025mhr}, powering human pose estimation, animation, and generation \cite{kanazawa2018end,yu2025humanram,zhu2024champ}. Increasingly, fields beyond vision and graphics also rely on them, from movement analysis in biomechanics \cite{keller2023skin} to anatomical localization in medical imaging \cite{guo2022smpl,shetty2023boss} and physical interaction in robotics \cite{ma2021autonomous}. For these applications, however, the outer surface alone is not enough: they need to know where bones and joints actually lie beneath the skin. Recent work has moved toward this goal by embedding skeletons inside surface models \cite{keller2022osso,keller2023skin}, separating bone parameters from surface shape \cite{park2025atlas,ferguson2025mhr}, predicting internal tissue from surface scans \cite{keller2024hit}, or jointly modeling skin and bones from medical images \cite{shetty2023boss}. Yet no existing model pairs a decoupled outer skin with a fine-grained, articulated skeleton whose per-vertebra placement is learned directly from clinical CT to capture individual skeletal variations.

\begin{figure}[t]
  \centering
  \includegraphics[width=\columnwidth]{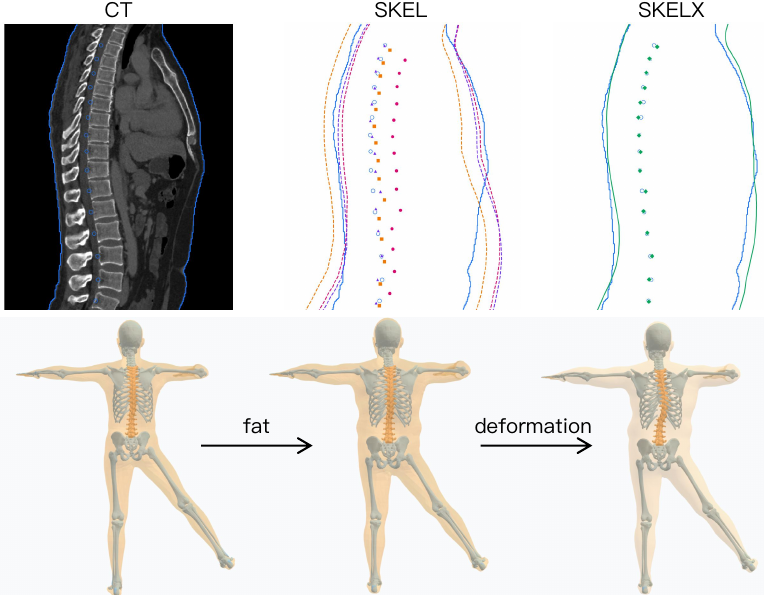}
  \caption{
    \textbf{SKEL-X overview.}
    \textbf{Top:} CT reference (blue), initial SKEL (magenta),
    fixed-shape SKEL fit (orange), and SKEL-X (green).
    Lines denote body contours; markers denote vertebral centers.
    \textbf{Bottom:} Decoupled body-shape (\textit{fat}) and spinal-deformation (\textit{deformation}) controls enabled by SKEL-X.
  }
  \label{fig:overview}
\end{figure}

\begin{figure*}[t]
  \centering
  \includegraphics[width=\textwidth]{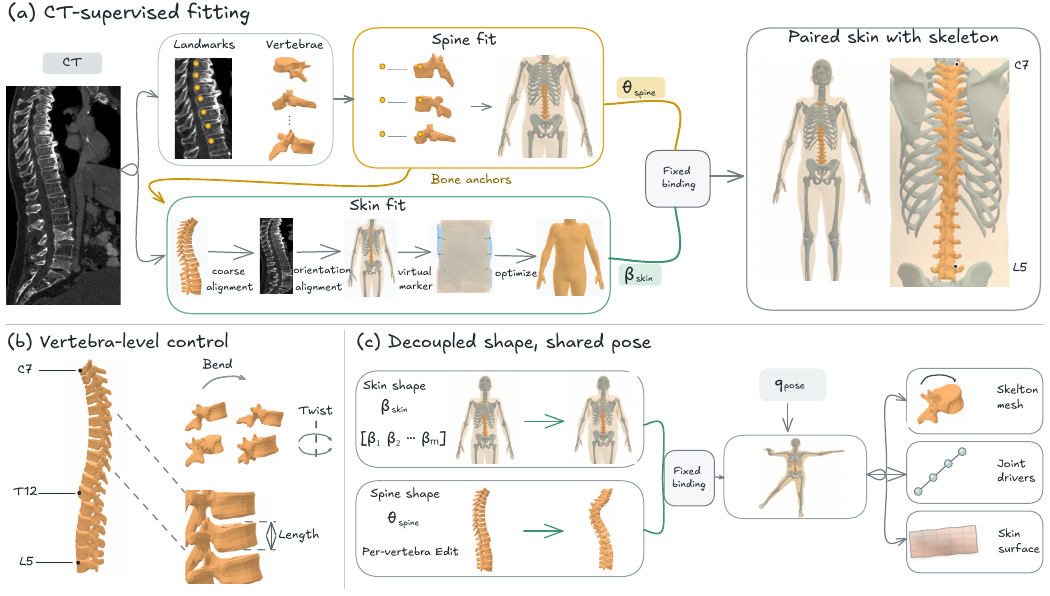}
  \caption{
    \textbf{Method overview of SKEL-X.}
    \textbf{(a) CT-supervised fitting:} The articulated spine ($\theta_{\text{spine}}$) is fitted to visible vertebral landmarks; the resulting bone anchors and virtual markers then guide MHR skin fitting ($\beta_{\text{skin}}$), yielding paired skin and skeleton.
    \textbf{(b) Vertebra-level control:} Each vertebra along the C7--L5 chain can be edited independently in position (inter-vertebral length) and orientation (bend, twist).
    \textbf{(c) Decoupled shape, shared pose:} Skin shape ($\beta_{\text{skin}}$) and per-vertebra edits ($\theta_{\text{spine}}$) are controlled separately, and both are driven by the shared pose ($q_{\text{pose}}$) to produce the skeleton mesh, joint drivers, and skin surface.
  }
  \label{fig:method}
\end{figure*}

Building such a model requires bridging two fundamental gaps. First, we need independent control over the 3D position and orientation of each vertebra to model person-specific spinal deformation, whereas existing models simplify the spine into three constant-curvature joints \cite{keller2023skin} or a single length scale \cite{park2025atlas,ferguson2025mhr}. Second, the anatomical skeleton must be decoupled from the skin to avoid entangling skeletal inference with soft-tissue and body-shape variation, and to enable independent control of internal bones and outer skin; existing biomechanical models tie bone geometry to surface shape \cite{keller2023skin}, while recent decoupled models rely on coarse, hand-crafted skeletons \cite{park2025atlas,ferguson2025mhr}.

To address these gaps, we introduce \textbf{SKEL-X}, a new, decoupled 3D body model that combines the expressive outer skin of MHR~\cite{ferguson2025mhr} with a fine-grained, articulated skeleton (\cref{fig:overview}). As shown in \cref{fig:method}(b--c), SKEL-X extends the biomechanical spine into an 18-vertebra articulated chain (C7--L5) with explicit per-vertebra degrees of freedom for 3D position and orientation. Skeleton geometry and MHR skin shape are parameterized separately, while skeletal motion drives the outer skin through a shared kinematic chain inherited from SKEL~\cite{keller2023skin}. Bone geometry is inherited from SKEL, while factorized spinal spaces for vertebra centers and 3D orientations are learned over the thoracolumbar span (T1--L5), alongside per-vertebra controls across all 18 levels, so SKEL-X supports both fine-grained spinal manipulation and learning from paired skin and skeleton data.

Existing body datasets primarily contain surface observations and lack the paired anatomical supervision~\cite{pavlakos2019expressive,guo2022smpl} needed to train SKEL-X. While clinical CT provides both skin and skeletal information, no established pipeline exists for constructing anatomically consistent skin–skeleton training pairs. To overcome this limitation, we introduce an anatomically anchored CT registration pipeline that jointly fits the MHR skin and articulated skeleton to clinical CT scans (\cref{fig:method}(a)). 
After extracting the 3D skin and individual vertebrae from CT, our pipeline resolves three clinical data challenges: (1) \textit{surface sliding}, where the skin slides along the torso without changing overall shape, which we fix by anchoring the skin fit to registered internal bones; (2) \textit{table-contact flattening} from lying down, which we separate from intrinsic body shape by fitting mainly to the anterior skin; and (3) \textit{incomplete views}, which we handle by updating only visible vertebrae and filtering out overly truncated scans. We apply this pipeline to thousands of CT scans from AbdomenAtlas \cite{li2025abdomenatlas} and TotalSegmentator \cite{skelxmethod_totalseg} to construct and release \textbf{AnaForge}, a massive dataset of 4,729 CT-registered 3D skin and skeleton pairs.

Experiments show that SKEL-X outperforms SKEL in per-vertebra registration (vertebral-center error 5.4 to 3.5\,mm), alongside independent control over outer skin and internal bones (\cref{fig:overview}, bottom). In summary, our main contributions are:
\begin{itemize}  
    \item \textbf{SKEL-X}, a decoupled 3D body model combining the expressive MHR skin with a fully articulated, per-vertebra skeleton via factorized skeletal spaces.
    \item \textbf{An anatomically anchored CT registration pipeline} that jointly fits outer skin and per-vertebra skeletons under surface sliding, table-contact flattening, and incomplete views.
    \item \textbf{AnaForge}, a large-scale public dataset of 4,729 CT-registered 3D skin--skeleton pairs, released with our model and code.
    
\end{itemize}
\section{Related Work}
\label{sec:related_work}

\paragraph{Parametric Body Surface Models.}
Statistical human models learned from 3D surface scans have evolved from early shape spaces and pose--shape factorization~\cite{skelx_allen,skelx_scape,skelx_hasler,skelx_lie,skelx_tensor,skelx_coreg,skelx_dyna} to vertex-based linear blend skinning in SMPL~\cite{loper2023smpl} and whole-body extensions in SMPL-X~\cite{pavlakos2019expressive} (integrating MANO~\cite{skelx_mano} and FLAME~\cite{skelx_flame}). Later works further improve surface realism through sparse or nonlinear pose corrections~\cite{osman2020star,xu2020ghum}, part-based modeling~\cite{skelx_supr}, and semantic trait controls~\cite{skelx_anny}. However, these models only capture the visible outer surface. Because joint locations are regressed from surface vertices, variations in soft tissue inadvertently alter the inferred skeleton, leaving internal spinal geometry unobserved and unconstrained.

\paragraph{Anatomical and Spine Modeling from Medical Scans.}
To model internal anatomy beneath the skin, early methods deform reference templates to match target surfaces~\cite{skelx_transfer,skelx_bodybuilding,skelx_kadlecek}, whereas recent methods learn directly from medical imaging. OSSO~\cite{keller2022osso} infers coarse skeletons from surface scans using DXA supervision, while HIT~\cite{keller2024hit} and SMPL-A~\cite{guo2022smpl} model tissues and organ deformations from MRI and CT. BOSS~\cite{shetty2023boss} jointly models skin, organs, and bones from CT, and Zhang et~al.~\cite{skelx_cttwin} bind CT-derived anatomy to a SMPL rig. Meanwhile, specialized clinical spine models capture relative vertebral poses~\cite{skelx_boisvert}, reconstruct 3D spines from radiographs or partial views~\cite{skelx_moura,skelx_meng}, or build patient-specific spine models from ultrasound and CT~\cite{skelx_hack,skelx_gould,skelx_peeters}. Yet a gap remains: whole-body medical models lack an articulated, per-vertebra skeleton decoupled from body shape, whereas specialized spine models are isolated from full-body kinematics and skin surfaces.

\paragraph{Decoupled and Biomechanical Body Models.}
Several works decouple skeletal structure from surface shape by learning mesh skeletons~\cite{skelx_skeletons}, setting bone lengths before surface synthesis~\cite{skelx_blsm}, binding surfaces to musculoskeletal templates~\cite{skelx_bash}, or standardizing animation rigs~\cite{skelx_soma}. Recently, ATLAS~\cite{park2025atlas} and MHR~\cite{ferguson2025mhr} separate skeletal bone parameters from surface shape bases with expressive nonlinear pose corrections, but they rely on hand-crafted animation rigs rather than true anatomical bones and lack per-vertebra spinal controls. Conversely, SKEL~\cite{keller2023skin} embeds an explicit biomechanical skeleton inside a body surface, yet ties bone dimensions to the surface shape space and simplifies the spine into three constant-curvature sections—preventing localized, per-vertebra adjustments (\cref{fig:overview}, top). \textbf{SKEL-X} unifies both paradigms: we combine the expressive, decoupled outer skin of MHR~\cite{ferguson2025mhr} with an articulated biomechanical skeleton~\cite{keller2023skin} extended via factorized skeletal spaces across T1--L5 (\cref{fig:method}). Trained on thousands of CT-registered skin--skeleton pairs in our \textbf{AnaForge} dataset, SKEL-X achieves both patient-specific spinal fidelity and independent skin-and-skeleton control.
\section{Method}
\label{sec:method}

\subsection{Overview and Problem Formulation}
\label{sec:method_overview}

\textbf{SKEL-X} is a parametric 3D human body model that decouples outer skin shape from an articulated internal skeleton (\cref{fig:method}).
Building upon MHR~\cite{ferguson2025mhr} and SKEL~\cite{keller2023skin}, it parameterizes skin and bones separately but drives both through a shared kinematic chain, so each can be edited independently while moving together.
It replaces native SKEL's three constant-curvature segments with an 18-vertebra articulated chain ($\mathrm{C7}$--$\mathrm{L5}$) with independent per-vertebra position and orientation control (\cref{fig:method}(b)).
Bone geometry and upper-body kinematic attachments are inherited from SKEL, so SKEL-X changes where each vertebra sits and how it is oriented.

Five parameter sets govern SKEL-X:
(1)~$\beta_{\text{skin}}\in\mathbb{R}^{45}$ controls MHR skin shape;
(2)~$\beta_{\text{body}}\in\mathbb{R}^{10}$ is native SKEL's bone shape, fixed during registration;
(3)~$q_{\text{pose}}\in\mathbb{R}^{46}$ controls skeletal pose;
(4)~$\theta_{\text{spine}}$ denotes explicit per-vertebra position and orientation controls across $\mathrm{C7}$--$\mathrm{L5}$; and
(5)~$z_{\text{skel}}=(z_c,z_r)$ parameterizes learned factorized spaces of per-vertebra centers and orientations (\cref{sec:method_model}).
These describe intrinsic shape and articulation.
A separate global rigid placement $g=(\boldsymbol{\rho},\mathbf{t})\in\mathbb{R}^{6}$, with $R_g=\exp([\boldsymbol{\rho}]_\times)$, positions the whole body without changing its internal geometry.
A fixed calibration $\kappa$ specifies the reference configuration, including the MHR scale and the native-to-world coordinate mapping.
The forward mapping
\begin{equation}
(V_{\text{skin}},V_{\text{skel}},J)=\mathcal{M}
(\beta_{\text{skin}},\beta_{\text{body}},q_{\text{pose}},z_{\text{skel}},
\theta_{\text{spine}},g;\kappa)
\label{eq:forward}
\end{equation}
outputs skin and skeleton meshes ($N_s{=}18{,}439$ and $N_b{=}247{,}252$ vertices) and 42 joint drivers, including 18 vertebral drivers spanning $\mathrm{C7}$--$\mathrm{L5}$.
Registration estimates $\theta_{\text{spine}}$ directly from the CT volume and does not use $z_{\text{skel}}$; $z_{\text{skel}}$ is learned afterwards from the registered corpus, so there is no circular dependency.

Given a CT volume $O$ with extracted body surface and per-vertebra landmarks, we register SKEL-X by solving
\begin{equation}
\begin{aligned}
A^{\ast}=\arg\min_{A}\;&E(O,\mathcal{M}(A))+R(A)\\
\text{s.t.}\;&\mathrm{supp}(A_{\text{local}})\subseteq\mathrm{visible}(O),
\end{aligned}
\label{eq:problem}
\end{equation}
where $A=(\beta_{\text{skin}},\theta_{\text{spine}},q_{\text{pose}},g)$ are the active parameters, $E$ measures agreement with $O$, and $R$ regularizes the fit.
Local anatomical updates are restricted by the visibility masks, whereas global placement $g$ is estimated from all available observations; unobserved anatomy contributes no data term.
This handles \textit{incomplete views}; \textit{surface sliding} and \textit{table-contact flattening} are resolved by the skin stage (\cref{sec:intro}).
\Cref{sec:method_registration} details the two-stage registration, \cref{sec:method_dataset} applies it to build \textbf{AnaForge}, and \cref{sec:method_model} defines the full SKEL-X model learned from it.

\subsection{Anatomically Anchored CT Registration}
\label{sec:method_registration}

Fitting a body model to clinical CT with a surface-only objective is ill-posed in three ways: the data cannot tell (i) a skin that has slid along the torso from one that sits correctly, (ii) table-induced flattening from intrinsic body shape, or (iii) a vertebra missing from the scan from one that is present (\cref{sec:intro}).
CT, however, observes bones directly.
We exploit this asymmetry: we first fit the spine to measured vertebrae, then use these bones as the missing constraint on the skin, with one module per ambiguity.
We therefore solve \cref{eq:problem} in two stages (\cref{fig:method}(a)):
\begin{equation}
\begin{aligned}
E\bigl(O,\mathcal{M}(A)\bigr) =\;&
E_{\text{skel}}\bigl(\theta_{\text{spine}},q_{\text{pose}},g;\,
\mathcal{V}(O)\bigr) \\
&+ E_{\text{skin}}\bigl(\beta_{\text{skin}},q_{\text{pose}};\,
\theta_{\text{spine}}^{\ast},g^{\ast},\mathcal{V}(O)\bigr),
\end{aligned}
\label{eq:reg_objective}
\end{equation}
where $\mathcal{V}(O) \subseteq \{\mathrm{T1},\dots,\mathrm{L5}\}$ is the set of vertebrae passing visibility and quality masks in scan $O$.
Loss terms, schedules, and hyperparameters are given in the Supplementary Material.

\paragraph{Stage I: Fitting the Skeleton to Visible Vertebrae.}
From the CT volume, we extract a center $\hat{c}_k$ (with confidence $w_k$) and an inter-vertebral length $\hat{\ell}_k$ for each visible level $k \in \mathcal{V}(O)$ (\cref{fig:method}(a), top), and $E_{\text{skel}}$ aligns the model's centers $c_k$ and lengths with them.
This is conventional landmark fitting except where data are missing, where it must not invent anatomy (\textit{incomplete views}): vertebrae outside $\mathcal{V}(O)$ receive zero gradient and keep their calibrated values, and axial twist stays frozen under center-only supervision until local orientation landmarks are observed.
Stage~I runs as a multi-step schedule under hard mesh-validity gates (\cref{fig:perlevel}).

\paragraph{Stage II: Bone-Anchored, Staged Skin Fitting.}
With the fitted skeleton $\theta_{\text{spine}}^{\ast}$ and global placement $g^{\ast}$ held as an internal anchor (and $\beta_{\text{body}}$ never re-opened), we fit the MHR skin by block-coordinate descent---shape ($\beta_{\text{skin}}$) and anchored surface refinement---under a mesh-validity guard, with $q_{\text{pose}}$ refined only within a small trust region around its Stage~I value.
Surface-specific rigid and scale refinements are kept separate from the shared $g$.
Two modules resolve the remaining ambiguities.

\textbf{Bone-anchored virtual markers (\textit{surface sliding}).}
Point-to-surface distance only measures how far the skin is from the CT boundary, not where along the torso it sits, so a skin that has slid still fits well.
We therefore attach virtual markers to the skin mesh at fixed barycentric coordinates and tie each to a vertebral level, which puts the missing axial constraint into $E_{\text{skin}}$.
Each marker's expected position relative to its vertebra is a population confidence ellipse $(\mu_m,\tau_m)$, estimated once on the external whole-body CT cohort Healthy-Total-Body-CTs~\cite{selfridge2023healthy}, pooling all of its body shapes, and then frozen; a robust penalty keeps the marker within it.
As the prior is external, it does not depend on AnaForge, and held-out levels remain available for validation (\cref{sec:registration}).

\textbf{Supine-aware anterior-driven refit (\textit{table-contact flattening}).}
Lying supine flattens the posterior torso, which would otherwise be absorbed into $\beta_{\text{skin}}$ or propagate to the lumbar spine.
We therefore supervise shape mainly with the anterior (chest-side) skin, down-weight the posterior surface in contact with the table, and leave its residual unfit, so contact deformation stays out of $\beta_{\text{skin}}$.
A physical trust region additionally caps per-step surface motion, and the refit is re-derived from a population initialization.

\subsection{The AnaForge Dataset}
\label{sec:method_dataset}

Applying our registration pipeline at scale to CT scans from AbdomenAtlas~\cite{li2025abdomenatlas} and TotalSegmentator~\cite{skelxmethod_totalseg}, we build \textbf{AnaForge}: 4{,}729 paired 3D skin and skeleton records that pass our quality gates (3{,}750 training, 507 validation, 472 test).
Each record stores four decoupled layers:
(i)~validated vertebral segments across the visible, quality-masked subset $\mathcal{V}(O) \subseteq \{\mathrm{T1},\dots,\mathrm{L5}\}$ ($\hat{c}_k, \hat{\ell}_k, w_k$);
(ii)~the raw CT-measured body surface $\mathcal{S}_{\mathrm{CT}}$;
(iii)~the registered MHR skin $(\beta_{\text{skin}}, V_{\text{skin}})$; and
(iv)~the registered skeleton $(\theta_{\text{spine}}, q_{\text{pose}}, V_{\text{skel}})$.
Every quantity carries a provenance tag (\emph{measured}, \emph{fitted}, \emph{inherited}, or \emph{transferred}), so downstream learning can filter supervision by observational evidence.
Unlike surface-only datasets such as AMASS~\cite{mahmood2019amass}, whose internal skeletons must be inferred from surfaces, AnaForge pairs real volumetric bone measurements with slide-free outer surfaces.
It serves as the training corpus for SKEL-X (\cref{sec:method_model}) and as a per-vertebra clinical benchmark (\cref{sec:experiments}).

\subsection{The SKEL-X Model}
\label{sec:method_model}

We now define the full \textbf{SKEL-X} model, learned from AnaForge (\cref{fig:method}(b--c))~\cite{ferguson2025mhr,keller2023skin}.

\paragraph{Factorized Spine Parameterization.}
We model population spinal morphology across the 18 levels $\mathcal{K}=\{\mathrm{C7},\mathrm{T1},\dots,\mathrm{T12},\mathrm{L1},\dots,\mathrm{L5}\}$ with two separate linear spaces: vertebral centers and 3D orientations.
In the pelvic frame $(Q_\kappa, o_\kappa)$ of the fixed calibration $\kappa$, the factorized codes $z_{\text{skel}}=(z_c, z_r)$ decode the spinal configuration as:
\begin{equation}
  \begin{aligned}
    & \mathbf{p} = \boldsymbol{\mu}_c + B_c z_c,
    \qquad
    \mathbf{r} = \boldsymbol{\mu}_r + B_r z_r, \\
    & \bar{R}_k = \mathcal{D}_{6\mathrm{D}}(r_k),
  \end{aligned}
  \label{eq:spine_parameterization}
\end{equation}
where $\mathbf{p}\in\mathbb{R}^{54}$ stacks the 18 3D centers, $\mathbf{r}\in\mathbb{R}^{108}$ stacks the 6D rotation features $r_k\in\mathbb{R}^6$~\cite{zhou2019continuity}, $(B_c, B_r)$ are learned basis matrices absorbing latent scalings, and $\mathcal{D}_{6\mathrm{D}}(\cdot)$ recovers $\mathrm{SO}(3)$ matrices via Gram--Schmidt orthonormalization.
Eq.~\eqref{eq:spine_parameterization} decodes absolute spinal configurations in the pelvic frame, not residuals relative to native SKEL.
Neither space is conditioned on $\beta_{\text{skin}}$ or $\beta_{\text{body}}$: $z_c$ modifies only centers, and $z_r$ only orientations.
Both are learned independently on the AnaForge training split from evidence-masked observations $\mathcal{V}(O)$, with orientation targets taken from registered 3D vertebral geometry and subspace dimensions chosen on the validation split.
At inference, $\mathrm{T1}$--$\mathrm{L5}$ are decoded or completed via $(B_c, B_r)$; $\mathrm{C7}$, outside the training support, uses a locked shared prior.

\paragraph{Explicit Per-Vertebra Controls.}
Decoded frames are mapped to the calibrated model frame via $x_k = o_\kappa + Q_\kappa p_k$ and $R_k = Q_\kappa\bar{R}_k$, then modified by explicit per-vertebra controls $\theta_{\text{spine}}=\{(\Delta x_k,\boldsymbol{\omega}_k)\}_{k\in\mathcal{K}}$ (\cref{fig:method}(b))~\cite{keller2023skin} to yield target frames $T_k = (R_k', x_k') \in \mathrm{SE}(3)$:
\begin{equation}
  x_k' = x_k + \Delta x_k,
  \qquad
  R_k' = R_k \exp\!\bigl([\boldsymbol{\omega}_k]_\times\bigr),
  \label{eq:per_vertebra_control}
\end{equation}
where $\Delta x_k\in\mathbb{R}^3$ is a translation in model coordinates (a unit axis times a signed displacement in mm) and $\boldsymbol{\omega}_k\in\mathbb{R}^3$ is a 3D rotation in vertebra $k$'s own decoded frame $R_k$ about its center.
Each edit acts locally: an orientation edit ($\Delta x_k=\mathbf{0}$) leaves all vertebral centers unchanged (\cref{fig:locality}).
Edits remain active at all 18 levels, including $\mathrm{C7}$, where the locked prior supplies only the base frame, so the model can fit anatomy outside the learned distribution.

\paragraph{Native Geometry Reuse and Skin Transport.}
As in ATLAS~\cite{park2025atlas}, skin identity never enters the skeleton: $\beta_{\text{skin}}$ drives only the MHR template $X_{\text{template}}(\beta_{\text{skin}})$, while $(\beta_{\text{body}}, q_{\text{pose}})$ rebuild the native SKEL~\cite{keller2023skin} skeleton at each evaluation.
Each vertebra $k\in\mathcal{K}$ is rigidly relocated from its recomputed native frame $C_k(\beta_{\text{body}},q_{\text{pose}})$ to its target frame $T_k = (R_k', x_k')$:
\begin{equation}
  v^{\mathrm{out}}_k \;=\; T_k\, C_k(\beta_{\text{body}},q_{\text{pose}})^{-1}\,
  v^{\mathrm{native}}_k ,\quad\, k \in \mathcal{K},
  \label{eq:relocate}
\end{equation}
preserving $\beta_{\text{body}}$-dependent bone geometry while delegating placement to $(z_{\text{skel}}, \theta_{\text{spine}})$.
Upper-body chains attach to fixed anatomical anchors---the head and cervical branch follow $\mathrm{C7}$, and the shoulder and arm branches follow $\mathrm{T3}$---so each native joint acts once.
The outer MHR skin is generated and transported through the shared kinematic chain via the fixed binding $W_{\kappa}$ (\cref{fig:method}(c))~\cite{ferguson2025mhr,keller2023skin}:
\begin{equation}
  \begin{aligned}
    & \widetilde V_{\text{skin}} \;=\; \mathrm{Transport}\Bigl( X_{\text{template}}(\beta_{\text{skin}}), \\
    & \qquad F(\beta_{\text{body}},\, q_{\text{pose}},\, z_{\text{skel}},\, \theta_{\text{spine}}),\; W_{\kappa}\Bigr).
  \end{aligned}
  \label{eq:transport}
\end{equation}
All intrinsic operations are evaluated in the calibrated model frame; the global placement is applied once, after skeletal editing and skin transport:
\begin{equation}
  V_a = R_g\widetilde V_a+\mathbf{t},
  \qquad a\in\{\text{skin},\text{skel}\},
  \label{eq:global_placement}
\end{equation}
where $\widetilde V_{\text{skel}}$ is the relocated skeleton from \cref{eq:relocate}.
Driver centers undergo the same rigid transformation, and driver orientations are left-multiplied by $R_g$.
At $g=\mathbf{0}$ this transformation is the identity.
With zero spinal codes ($z_c=\mathbf{0}, z_r=\mathbf{0}$) and zero local edits ($\theta_{\text{spine}}=\mathbf{0}$), SKEL-X decodes the learned population spine, with the locked prior at $\mathrm{C7}$.
Implementation details on the skin binding $W_{\kappa}$, locked priors, and solver settings are in the Supplementary Material.
\section{Experiments}
\label{sec:experiments}

\subsection{Setup}
\label{sec:setup}

\paragraph{Data.}
Registration and model experiments use \textbf{AnaForge} (\cref{sec:method_dataset}): 4{,}729 patient-disjoint skin--skeleton pairs that pass quality gates from 9{,}262 collected AbdomenAtlas~\cite{li2025abdomenatlas} and TotalSegmentator~\cite{skelxmethod_totalseg} scans, split into 3{,}750/507/472 for train/val/test.
Spine registration is evaluated on two independently sampled held-out cohorts (22 TotalSegmentator and 100 AbdomenAtlas cases); skin fitting on a separate 926-case split stratified by bone coverage, body size, and missing vertebral levels.

\paragraph{Metrics and baseline.}
Over the 17 supervised thoracolumbar levels ($\mathrm{T1}$--$\mathrm{L5}$), we report vertebral-center error (mm), orientation error ($^\circ$), and inter-vertebral segment-length error (mm), as mean and worst case over observed levels $\mathcal{V}(O)$; skin fitting is measured by CT-to-skin RMS distance and a held-out sliding residual (\cref{sec:registration}).
Errors are measured against CT-extracted vertebral centers, so they quantify fitting capacity rather than learned generalization.
We compare with native SKEL~\cite{keller2023skin} and its three constant-curvature spine joints, using identical inputs and visibility masks; in registration, ``SKEL-X'' denotes the explicit per-vertebra controls $\theta_{\text{spine}}$.

\subsection{Anatomy-Aware CT Registration}
\label{sec:registration}

Registration tests the two gaps from \cref{sec:intro} directly: whether a body model can place \emph{individual} vertebrae, and whether it can fit the skin \emph{without losing the skeleton beneath it}.
Surface-only models cannot be scored on either, as they have no vertebrae; we therefore compare with SKEL, the closest model with an explicit biomechanical spine.
We fit the spine first and the skin second, anchored to the fitted bones (\cref{fig:method}(a)).

\begin{figure}[t]
  \centering
  \includegraphics[width=\columnwidth]{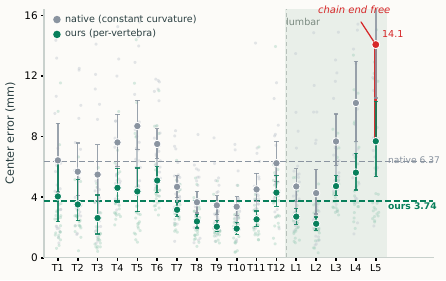}
  \caption{
    \textbf{Per-vertebra center error across T1--L5} (24-case development set).
    SKEL's error grows toward the free lumbar end; SKEL-X stays low throughout (mean 3.74 vs.\ 6.37\,mm).
  }
  \label{fig:perlevel}
\end{figure}

\paragraph{Spine registration.}
We fit native SKEL's three constant-curvature joints to the same vertebral observations on the 24-case development set.
Giving SKEL more optimization steps barely helps: the mean vertebral-center error goes from 6.37\,mm to 5.97\,mm at $2\times$ the budget and 5.94\,mm at $4\times$, still far above our 3.74\,mm below.
The remaining error is set by the parameterization, not by the optimizer.
Under the same conditions, per-vertebra control reaches 3.74\,mm.
The gap is largest where the chain ends free (\cref{fig:perlevel}): constant-curvature error reaches 14.1\,mm at $\mathrm{L5}$ and 10.2\,mm at $\mathrm{L4}$, which our model nearly halves to 7.7 and 5.6\,mm.

The gap holds on both held-out cohorts (\cref{tab:spine}): mean center error falls from 5.84 to \textbf{3.88\,mm} (TotalSegmentator) and from 5.39 to \textbf{3.54\,mm} (AbdomenAtlas), with paired per-case improvements of $-1.96$\,mm [CI $-2.41,-1.58$] and $-1.84$\,mm [CI $-2.05,-1.65$].
Worst-case center error drops by about 30\% (12.72 to 8.77\,mm; 11.25 to 7.89\,mm) and segment-length error by roughly a third.
Orientation improves only modestly (9.34$^\circ$ to 8.71$^\circ$): the gain lies in center placement, which per-vertebra controls directly govern.
This holds although SKEL receives ten times the optimization budget (3{,}100 vs.\ 300 joint steps).

\begin{table}[t]
\centering
\caption{\textbf{Held-out spine registration.} Vertebral-center error (mean [95\% CI] and worst case, mm), orientation error (Dir., $^\circ$), and segment-length error (Seg., mm). SKEL-X uses 300 joint steps, SKEL 3{,}100.}
\label{tab:spine}
\small
\setlength{\tabcolsep}{3pt}
\begin{tabular}{@{}ll cccc@{}}
\toprule
Cohort & Method & Center$\downarrow$ & Worst$\downarrow$ & Dir.$\downarrow$ & Seg.$\downarrow$ \\
\midrule
TotalSeg.    & SKEL   & 5.84 {\scriptsize[4.80, 7.12]} & 12.72 & 9.34 & 2.28 \\
($n{=}22$)   & SKEL-X & \textbf{3.88} {\scriptsize[3.42, 4.42]} & \textbf{8.77} & \textbf{8.71} & \textbf{1.54} \\
\midrule
AbdomenAtlas & SKEL   & 5.39 {\scriptsize[4.93, 5.90]} & 11.25 & 9.16 & 2.31 \\
($n{=}100$)  & SKEL-X & \textbf{3.54} {\scriptsize[3.25, 3.87]} & \textbf{7.89} & \textbf{8.52} & \textbf{1.46} \\
\bottomrule
\end{tabular}
\end{table}
\paragraph{Bone-anchored skin fitting (\textit{surface sliding}).}
Surface-only fitting optimizes distance to the CT boundary, which cannot see whether the skin sits at the right height relative to the skeleton.
\cref{tab:skin} traces the skin stage on the 926-case split (562 cases with complete multi-stage inputs).
Initialization and shape ($\beta_{\text{skin}}$) fitting bring the surface RMS from meters to 11.3\,mm.
Freeing all degrees of freedom without anatomical constraints (\texttt{+ full-DoF, unanchored}) scores best on surface distance (10.4\,mm), whereas our bone anchors and virtual markers (\texttt{+ markers}) score 11.6\,mm.

This 1.24\,mm \emph{advantage} is the failure mode: point-to-surface distance only measures how far the skin is from the CT boundary, not where along the boundary it sits, so the skin can slide up or down the torso and still score well.
We therefore measure sliding directly, as the height residual on held-out vertebral markers ($\mathrm{L1}$, $\mathrm{L3}$; never used in fitting).
Without markers it reaches 25.7\,mm (median 22.1\,mm), against \textbf{14.2\,mm} (median \textbf{13.5\,mm}) with them: a paired degradation of $+11.47$\,mm on average (median $+8.65$\,mm, 95\% CI $[+7.47,+9.52]$), worse in 79\% of cases.
The residual is measured against a calibrated skin-height prior rather than independent landmark ground truth, so the paired difference is the signal.
Probe-case and component ablations are in the Supplementary Material.

\begin{table}[t]
\centering
\caption{\textbf{Bone-anchored skin fitting, stage by stage} ($n{=}562$).
\textbf{Surface}: CT-to-skin RMS distance (mm, mean [95\% CI]).
\textbf{Slide}: height residual on held-out $\mathrm{L1}/\mathrm{L3}$ (mm, mean / median).}
\label{tab:skin}
\small
\setlength{\tabcolsep}{5pt}
\begin{tabular}{@{}l r r@{}}
\toprule
Stage & Surface$\downarrow$ & Slide$\downarrow$ \\
\midrule
Single-view init.            & 3486 & --- \\
+ similarity                 & 111  & --- \\
Full init.                   & 16.3 & --- \\
+ shape ($\beta_{\text{skin}}$) & 11.3 & --- \\
\midrule
+ full-DoF (unanchored)      & \textbf{10.4} {\scriptsize[10.0, 10.7]} & 25.7 / 22.1 \\
+ markers (ours)             & 11.6 {\scriptsize[11.2, 12.0]} & \textbf{14.2} / \textbf{13.5} \\
\bottomrule
\end{tabular}
\end{table}

\paragraph{Robustness to clinical CT artifacts.}
Clinical CT is not a clean surface scan, and these artifacts are what a surface-trained model cannot handle (\cref{sec:intro}).

\textit{Table-contact flattening.}
Lying supine, the torso at $\mathrm{L3}$ is 73\,mm thinner front-to-back than standing-trained shape spaces expect, and fitting this surface directly distorts $\beta_{\text{skin}}$.
Separating contact deformation from intrinsic shape (\cref{sec:method_registration}) fixes this: a physical trust region on per-step motion lowers the skin error from 23.26 to 16.88\,mm, and the anterior-driven refit from a population initialization reduces it to 4.57\,mm.

\textit{Incomplete views.}
Many CT scans cover only part of the spine: 1{,}313 of 9{,}262 scans do not reach $\mathrm{T8}$.
Forcing updates across the full spine on such scans degrades segment length by 0.59\,mm, beyond our 0.5\,mm quality threshold, whereas updating only the visible vertebrae $\mathcal{V}(O)$ passes all ten incomplete-view settings.
With ten visible vertebrae, SKEL-X reaches 2.5\,mm center error versus 11.9\,mm for native SKEL, and stays within 0.5--2.5\,mm from $10/18$ to $17/18$ visible levels versus 3.5--13.2\,mm for SKEL (\cref{fig:partial_fov}; single-case analysis, details in the Supplementary Material).

\begin{figure}[t]
  \centering
  \includegraphics[width=\columnwidth]{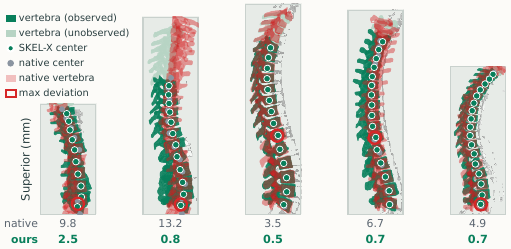}
  \caption{
    \textbf{Registration under incomplete views} (single case, $10/18$--$17/18$ visible levels).
    \textbf{Left:} Side-view overlays of SKEL (red/gray) and SKEL-X (green) on CT landmarks (blue); red circles mark SKEL's largest drift.
    \textbf{Right:} Mean center error versus number of visible levels.
  }
  \label{fig:partial_fov}
\end{figure}

\subsection{Evaluating the SKEL-X Parametric Model}
\label{sec:model_experiments}

Having validated CT registration, we now evaluate the resulting \textbf{SKEL-X} parametric model itself (\cref{sec:method_model}): whether its parameters provide decoupled, localized control, and whether its learned factorized spaces capture individual spinal anatomy beyond a fixed template.
Controlled parameter interventions use fixed reference configurations, while statistical evaluations run on the frozen 507-case AnaForge validation split (6{,}037 valid vertebral observations across $\mathrm{T1}$--$\mathrm{L5}$).
The Supplementary Material gives full response matrices, per-case error distributions, baselines, and reproducibility checks.
These tests verify the control contract and representation capacity, not anatomical accuracy.

\begin{figure}[t]
  \centering
  \includegraphics[width=\columnwidth]{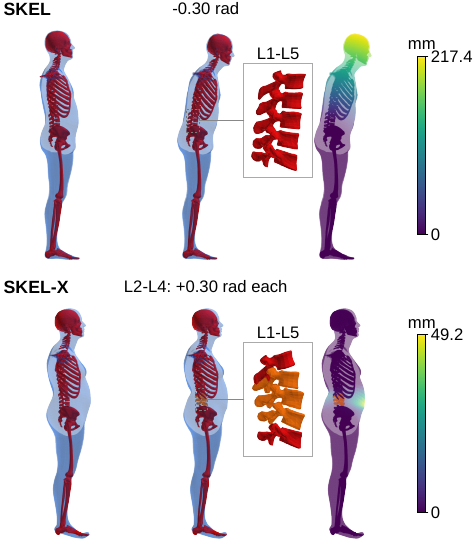}
  \caption{
    \textbf{Localized spinal editing.} Reference, edited, and per-vertex surface displacement (mm) for SKEL and SKEL-X.
    A SKEL spinal edit moves the surface up to the head, while editing three SKEL-X vertebrae moves only the lumbar region.
  }
  \label{fig:locality}
\end{figure}

\paragraph{Decoupled and localized parameter control.}
We first verify that explicit per-vertebra edits ($\theta_{\text{spine}}$) provide localized, rigid control across all 18 levels ($\mathrm{C7}$--$\mathrm{L5}$).
Across 232 forward evaluations with translations ($\pm 5$\,mm) and rotations ($\pm 5^\circ$) under baseline and perturbed body shapes, edited vertebral frames reach their targets within numerical precision (errors below $10^{-12}$\,mm and $10^{-12}$$^\circ$), and non-target vertebrae remain invariant.
This is what native SKEL cannot do (\cref{fig:locality}): its spinal edit of $-0.30$\,rad propagates along the whole chain and displaces the surface by up to 217.4\,mm, up to the head, whereas editing $\mathrm{L2}$--$\mathrm{L4}$ by $+0.30$\,rad each in SKEL-X moves only the lumbar region in this configuration (at most 49.2\,mm).

We next confirm that skin and skeletal parameter families remain strictly decoupled.
In controlled interventions across MHR skin identity ($\beta_{\text{skin}}$) and native skeletal shape ($\beta_{\text{body}}$) under fixed pose and spinal codes, varying $\beta_{\text{skin}}$ alone leaves all internal bone vertices and vertebral driver frames completely invariant.
Conversely, varying $\beta_{\text{body}}$ produces nonzero transported-surface displacements (mean 17.94--17.95\,mm, max 53.05\,mm) while leaving vertebral driver centers and orientations unchanged to numerical precision.
Thus, surface identity can vary without shifting the skeleton, and global bone geometry can deform the transported surface without taking ownership of spinal placement (tested parameter combinations, per-array changes, and repeat-run identity are in the Supplementary Material).

\paragraph{Representing and completing individual spines.}
Next, we test whether our learned factorized spinal spaces ($z_c, z_r$) capture individual anatomy rather than collapsing to a single template.
When encoding the observed levels of each validation scan, the learned spaces reconstruct registered vertebral centers to \textbf{0.383\,mm} and registration-derived 3D orientations to \textbf{0.341$^\circ$}, compared with 10.221\,mm and 3.928$^\circ$ for the locked shared prior.
Crucially, activating $z_c$ alone improves center reconstruction (to 0.383\,mm) while leaving orientation error unchanged (3.928$^\circ$), and activating $z_r$ alone improves orientation (to 0.341$^\circ$) without altering centers (10.221\,mm), confirming strict factorization between position and orientation (full ablation breakdown in the Supplementary Material).
\begin{table}[t]
\centering
\caption{\textbf{Completion of withheld vertebral levels} (507 validation records, 4{,}563 windows). Center (mm) and orientation ($^\circ$) errors of endpoint interpolation (Interp.) and ours on the locations where interpolation is defined (coverage in Supplementary Material).}
\label{tab:model_completion}
\small
\setlength{\tabcolsep}{0pt}
\begin{tabular*}{\columnwidth}{@{\extracolsep{\fill}}lcccc@{}}
\toprule
Hidden span
& \multicolumn{2}{c}{Center$\downarrow$ (mm)}
& \multicolumn{2}{c}{Orientation$\downarrow$ ($^\circ$)} \\
\cmidrule(lr){2-3}\cmidrule(l){4-5}
& Interp. & Ours & Interp. & Ours \\
\midrule
Single level & 4.804 & \textbf{0.692} & 1.239 & \textbf{0.673} \\
Three levels & 5.793 & \textbf{1.376} & 1.606 & \textbf{1.085} \\
Five levels  & 7.926 & \textbf{2.171} & 2.062 & \textbf{1.500} \\
\bottomrule
\end{tabular*}
\end{table}

Reconstructing visible levels does not establish whether the model can infer missing ones under incomplete views.
We therefore withhold one, three, or five consecutive vertebrae across 4{,}563 validation windows and estimate $(z_c, z_r)$ solely from the remaining visible observations.
As shown in \cref{tab:model_completion}, SKEL-X substantially outperforms linear/geodesic endpoint interpolation across all missing spans.
When five consecutive vertebrae are withheld, our factorized spaces recover the missing spine at \textbf{2.171\,mm} center error and \textbf{1.500$^\circ$} orientation error, versus 7.926\,mm and 2.062$^\circ$ for interpolation---a paired center-error reduction of 5.755\,mm (95\% CI $[5.591, 5.902]$).
Note that both reconstruction and completion are evaluated against registered spinal configurations in the calibrated pelvic reference frame rather than direct CT landmarks; comparisons against zero-code and locked-prior baselines are included in the Supplementary Material.

We further compare the learned spinal space with native SKEL's three-joint spine on the same registered spines; protocols, per-case results, and limitations are in the Supplementary Material.

\subsection{Downstream Clinical Applications}
\label{sec:downstream}

As motivated in \cref{sec:intro}, \textbf{SKEL-X} is designed to provide anatomically faithful body representations and paired training data for clinical analysis.
We validate its downstream utility across two representative clinical tasks (full experimental protocols and model configurations are provided in the Supplementary Material).

\paragraph{Scoliosis classification from spinal parameters.}
\textbf{SKEL-X's per-vertebra parameters retain the spinal information needed to recognize scoliosis.}
Spinal deformity appears as per-vertebra lateral shift and axial rotation.
On a subset of AbdomenAtlas, we label subjects as scoliotic or normal by thresholding spinal curvature, and use the fitted per-vertebra parameters and spinal codes ($z_{\text{skel}}, \theta_{\text{spine}}$) as descriptors.
After standardization and PCA to 36 dimensions, a logistic regression classifier reaches \textbf{79.2\%} accuracy, \textbf{0.814} AUROC, and \textbf{0.777} average precision.

\paragraph{AnaForge as large-scale training data for robotic ultrasound.}
\textbf{AnaForge improves robotic ultrasound kidney targeting by supplying large-scale paired data.}
Robotic ultrasound must infer deep organ targets from the body surface, which requires paired surface--internal data at scale, yet whole-body CT with such pairs is scarce: the prior cohort~\cite{selfridge2023healthy} has only $n{=}30$.
AnaForge provides 4{,}729 pairs, over 150$\times$ more, and its pairs are measured rather than inferred: bones come from CT volumes and skin is slide-free (\cref{sec:registration}), even though the scans are partial.
Using our prior organ-estimation framework, we train under matched networks, schedules, and scanning protocols, either on whole-body CT only or jointly with AnaForge.
We evaluate virtual ultrasound targeting on the unseen PET/CT dataset \texttt{QUADRA\_HC}~\cite{gutschmayer2025whole} (48 healthy volunteers; 192 right-kidney placements), measuring the coverage error rate: the fraction of predicted probe poses whose longitudinal and transverse views both miss the ground-truth kidney.
Adding AnaForge reduces right-kidney coverage error from \textbf{2.1\%} to \textbf{1.6\%}, so routine partial clinical CT archives can stand in for scarce whole-body scans.
\section{Conclusion}
\label{sec:conclusion}

We presented \textbf{SKEL-X}, a decoupled 3D body model that pairs MHR outer skin with an 18-vertebra ($\mathrm{C7}$--$\mathrm{L5}$) articulated skeleton, controlled through per-vertebra edits and factorized center and orientation spaces.
To train it, we built a two-stage CT registration pipeline that fits the spine to visible vertebrae and then anchors the skin to the fitted bones, resolving \textit{surface sliding}, \textit{table-contact flattening}, and \textit{incomplete views}.
Applied to AbdomenAtlas and TotalSegmentator, it yields \textbf{AnaForge}, 4{,}729 provenance-tagged skin--skeleton pairs.
On held-out cohorts, SKEL-X lowers vertebral-center error from 5.4 to 3.5\,mm relative to native SKEL and reduces surface sliding by 11.47\,mm; AnaForge improves robotic ultrasound kidney targeting, and SKEL-X parameters support scoliosis classification.
SKEL-X inherits bone geometry from SKEL and learns vertebral placement; learning bone shape from CT is a natural next step.

\clearpage
\section*{LLM Usage Statement}

The authors take full responsibility for all submitted content, regardless of any use of LLMs or AI tools. The tools used in this work were OpenAI (ChatGPT/GPT), Anthropic (Claude), and Moonshot (Kimi). Below, we report the highest level of LLM or AI-tool involvement at each stage of this work, using two levels: \emph{Assist} (editing or refining author-produced content) and \emph{Generate} (the authors reviewed, edited, or approved tool-generated work obtained through one-shot or interactive use).

\begin{itemize}
\item \textbf{Generate} --- writing and editing text (language, restructuring, drafting prose).
\item \textbf{Assist} --- related work and citations.
\item \textbf{Generate} --- code and implementation.
\item \textbf{Assist} --- experiments (design, execution, and analysis of results).
\item \textbf{Assist} --- figures, diagrams, and visual material.
\item \textbf{No LLM use} --- data (synthetic data, dataset creation, annotation); skeleton and skin come from existing automatic segmentation tools (Sec.~4.1).
\item \textbf{Assist} --- research ideas, hypotheses, claims, or conclusions.
\end{itemize}

In addition, we provided the full manuscript, or major parts of it, to these models to obtain reviewer-style feedback.

{
    \small
    \bibliographystyle{ieeenat_fullname}
    \bibliography{main}
}

\ifdefined\skelxstandalonesupplement
\twocolumn[{%
\centering
\Large\textbf{From Surface to Interior: Articulated Fine-Grained Body Modeling}\\
\Large\textbf{with Decoupled Skin and Skeleton}\\
\vspace{0.5em}
Supplementary Material \\
\vspace{1.0em}}]
\else
\clearpage
\maketitlesupplementary
\fi
\renewcommand{\thepage}{S\arabic{page}}
\setcounter{page}{1}
\setcounter{section}{0}
\renewcommand{\thesection}{\Alph{section}}
\renewcommand{\theHsection}{supp.\Alph{section}}
\setcounter{table}{0}
\renewcommand{\thetable}{S\arabic{table}}
\renewcommand{\theHtable}{supp.\arabic{table}}
\setcounter{figure}{0}
\renewcommand{\thefigure}{S\arabic{figure}}
\renewcommand{\theHfigure}{supp.\arabic{figure}}
\setcounter{equation}{0}
\renewcommand{\theequation}{S\arabic{equation}}
\renewcommand{\theHequation}{supp.\arabic{equation}}

\section*{Supplementary Overview}
Sections~\ref{sec:supp-model-details}--\ref{sec:supp-registration-experiments} cover the base model, CT registration, dataset accounting, and additional registration experiments. Section~\ref{sec:supp-ipc} presents Identity-conditioned Pose Correctives (IPC), a separately trained skin extension. Section~\ref{sec:supp-model} evaluates control, reconstruction, completion, and a native SKEL pilot for the base model. Sections~\ref{sec:supp-downstream} and~\ref{sec:supp-reproducibility} give the downstream protocols and release plans.

\section{SKEL-X Model Details}
\label{sec:supp-model-details}

\subsection{Parameters and coordinate conventions}
SKEL-X separates surface identity, native bone geometry, spinal placement, and articulation. Table~\ref{tab:supp-parameters} lists the parameter families. The 18 explicitly editable levels are the vertebrae $\mathrm{C7}$ (cervical), $\mathrm{T1}$--$\mathrm{T12}$ (thoracic), and $\mathrm{L1}$--$\mathrm{L5}$ (lumbar), whereas the learned center and orientation spaces have observational support only over $\mathrm{T1}$--$\mathrm{L5}$. The reference configuration $\kappa$ fixes the coordinate calibration, native reference pose, and binding resources.

\begin{table}[!ht]
\centering\small
\caption{Parameter families in the frozen forward model. The pose vector keeps the native locked-coordinate policy. Orientation proxy denotes a registration-derived vertebral frame (Sec.~\ref{sec:supp-learning}).}
\label{tab:supp-parameters}
\setlength{\tabcolsep}{3pt}
\begin{tabular}{@{}llr@{}}
\toprule
Parameter & Role & Dimension\\
\midrule
$\beta_{\mathrm{skin}}$ & MHR surface identity & 45\\
$\beta_{\mathrm{body}}$ & Native SKEL bone shape & 10\\
$q_{\mathrm{pose}}$ & Native skeletal pose & 46\\
$z_c$ & Learned center code & 16\\
$z_r$ & Learned orientation-proxy code & 16\\
$\Delta x_k$ & Explicit center displacement & $18\!\times\!3$\\
$\omega_k$ & Local rotation vector & $18\!\times\!3$\\
$g=(\rho,t)$ & Global rigid placement & 6\\
\bottomrule
\end{tabular}
\end{table}

Centers and translations are reported in millimeters, and rotation vectors are in radians. The bone editor internally uses meters, with explicit conversion at the interface. Learned centers are expressed in a calibrated pelvic frame with orthonormal axes $Q_\kappa$ and origin $o_\kappa$. Before global placement, a decoded center $p_k$ and orientation $\bar R_k$ become
\begin{equation}
 x_k=o_\kappa+Q_\kappa p_k,\qquad
 R_k=Q_\kappa\bar R_k.
\end{equation}
The editor adds $\Delta x_k$ in calibrated model coordinates and right-multiplies a local rotation, where $[\omega]_\times$ denotes the skew-symmetric matrix of $\omega$:
\begin{equation}
 x'_k=x_k+\Delta x_k,\qquad
 R'_k=R_k\exp([\omega_k]_\times).
\label{eq:supp-explicit-edit}
\end{equation}
A rotation-only edit leaves the target center unchanged.

\subsection{Skeletal reconstruction and skin transport}
\label{sec:supp-skin}
Native SKEL~\cite{keller2023skin} supplies bone geometry and the underlying pose-dependent configuration. At each evaluation, the editor rebuilds the native skeleton at the requested $(\beta_{\mathrm{body}},q_{\mathrm{pose}})$ and measures its current vertebral frames $C_k$. It also measures reference-pose frames $A_k$ at the same bone shape. These references are recomputed rather than reused across different shapes.

Writing $T_k=(R'_k,x'_k)$ for the target frame, vertices owned by vertebra $k$ are rigidly relocated as
\begin{equation}
 \widetilde v_k=T_k C_k^{-1}v_k^{\mathrm{native}}.
\label{eq:supp-bone-relocation}
\end{equation}
Head and cervical attachments follow $\mathrm{C7}$; shoulder and arm attachments follow $\mathrm{T3}$. Their attachment correction uses $T_k A_k^{-1}$, not the current-frame transform in Eq.~\eqref{eq:supp-bone-relocation}. The remaining bone groups, including the pelvis, legs, and ribs, retain their current native geometry under these explicit spinal edits. The global rigid transform is then applied to bone vertices and driver frames once.

\paragraph{Fixed MHR binding.}
The outer surface uses MHR~\cite{ferguson2025mhr} identity templates and a fixed 42-driver binding, comprising 24 native driver slots and 18 vertebral slots. A fixed asset-level similarity bridge maps both the MHR template and the canonical reference frames into shared coordinates. Let $X_i(\beta_{\mathrm{skin}})$ be a bridged template vertex, $w_{ij}$ its binding weight to driver $j$, $F_j^{\mathrm{ref}}$ the fixed reference driver, and $F_j^{\mathrm{out}}$ the current output driver. The delivered surface is
\begin{equation}
 v_i^{\mathrm{skin}}=\sum_{j=1}^{42}
 w_{ij}F_j^{\mathrm{out}}(F_j^{\mathrm{ref}})^{-1}
 X_i(\beta_{\mathrm{skin}}).
\label{eq:supp-mhr-transport}
\end{equation}
Here homogeneous coordinates are implicit. The output drivers already contain global placement, so the MHR adapter does not apply $g$ again. Weights are finite and nonnegative, their row sums are checked within $10^{-6}$ of one, and the input face topology is preserved. The same binding is reused when skin identity changes. Skin identity is never passed to the bone generator.

The base forward uses the fixed template-and-transport mapping above and does not reproduce the native MHR pose-dependent correction. Section~\ref{sec:supp-ipc} describes Identity-conditioned Pose Correctives (IPC), a separate learned residual extension; all other results use the base model without IPC.

\subsection{Learning the factorized spinal spaces}
\label{sec:supp-learning}
The center and orientation blocks are learned independently from registered spinal configurations. Their targets describe registered anatomy in the calibrated pelvic frame, not unposed CT-derived bone shape. A separate ten-component principal component analysis (PCA) model parameterizes native skeletal shape coefficients; it does not learn new bone surface geometry from CT.

For either spinal block, let $y_{ik}$ denote the observed feature vector for record $i$ and level $k$, and let $\Omega$ contain valid, supported observations. With level means $\mu_k$, level loadings $W_k$, record codes $z_i$ (rows of $Z$), and ridge penalty $\lambda$, masked alternating least squares minimizes
\begin{equation}
\begin{split}
 \mathcal L(\mu,W,Z)={}&
 \sum_{(i,k)\in\Omega}\|y_{ik}-\mu_k-W_k z_i\|^2\\
 &+\lambda\bigl(\|Z\|_F^2+\|W\|_F^2\bigr).
\end{split}
\label{eq:supp-masked-learning}
\end{equation}
The mean is not penalized, and missing entries contribute no data term. Updates alternate between record-specific codes and level-specific loadings. A new record is ridge-encoded from its available levels using the selected penalty. Latent scaling can be absorbed into the saved basis, yielding the mean-plus-basis form used in the main paper.

Model selection uses the 507-record validation split. Candidate dimensions are $\{0,2,4,8,12,16\}$ and penalties are $\{0,0.01,0.1,1\}$, with at most 100 alternating rounds. Candidate configurations and their best-round snapshots are selected using hidden-level error on the validation split. The selected center block uses 16 components, $\lambda=1$, and 100 rounds. The orientation-proxy block uses 16 components, $\lambda=0.01$, and 13 rounds. Each selected configuration is refitted on all 3,750 training records for its selected number of rounds.

The center block stacks 18 three-dimensional centers. The orientation block stacks 18 six-dimensional rotation features. For the two three-vectors $(a,b)$ of a decoded six-dimensional feature, rotation recovery uses
\begin{equation}
\begin{aligned}
 e_1&=a/\|a\|,\quad u=b-(b^\top e_1)e_1,\\
 e_2&=u/\|u\|,\quad R=[e_1\ e_2\ e_1\!\times\!e_2].
\end{aligned}
\end{equation}
Degenerate inputs are rejected. Orientation features are derived from registered geometry rather than independent CT measurements of axial twist. Unsupported $\mathrm{C7}$ uses a locked shared prior for its base frame while retaining explicit editing controls. Zero spinal codes decode the learned population means on supported levels, not the original native SKEL reference spine.

\section{CT Registration Details}
\label{sec:supp-registration}

\subsection{Observations and evidence masks}
Spine registration uses CT-derived vertebral centers and adjacent-center segments. The main scoring domain is $\mathrm{T1}$--$\mathrm{L5}$: 17 centers and 16 possible adjacent segments. A center is active when its confidence is at least 0.5, and a segment is active only when both endpoints are active. Confidence determines a Boolean admission mask rather than a continuous weight in the center loss. Missing target lengths are not inserted into the objective.

Registration and model decoding are separate procedures. The registration experiments fit explicit spinal parameters to CT observations without using the subsequently learned population codes. Skin fitting then takes the resulting skeleton as fixed evidence. The MHR surface stage may refine its own restricted pose and scale parameters; this does not reopen the fitted Spine geometry.

\subsection{Spine objective and optimization}
\label{sec:supp-loss}
Let $m_k$ be the active-center mask, $a_s$ the active-segment mask, and $\hat c_k$, $\hat\ell_s$, $\hat d_s$ the observed centers, lengths, and unit segment directions. With model values $c_k$, $\ell_s$, $d_s$, the basic objective is
\begin{equation}
\begin{split}
 L_{\mathrm{spine}}={}&
 \frac{\sum_k m_k\|c_k-\hat c_k\|^2}{\sum_k m_k}
 +0.5\frac{\sum_s a_s(\ell_s-\hat\ell_s)^2}{\sum_s a_s}\\
 &+10^{-3}\frac{\sum_s a_s\|d_s-\hat d_s\|^2}{\sum_s a_s}
 +L_{\mathrm{prior}}.
\end{split}
\label{eq:supp-spine-loss}
\end{equation}
An unavailable term contributes no data constraint. Geometry is expressed in meters during optimization. The prior is $L_{\mathrm{prior}}=\sum_u\lambda_u\operatorname{mean}(\gamma_u^2)$ with term weights $\lambda_u$ and deviations $\gamma_u$. For native pose, shape, and translation, $\gamma_u$ is the deviation from the input reference of the optimization call. The spinal parameters are the regional scales (region), per-segment residual displacements (residual), bend angles (bend), and axial twist (twist); for these, $\gamma_u$ is the raw spinal control, regularized toward zero. The segment-residual weight is $10^{-2}$ and the other configured prior weights are $10^{-4}$. In joint continuation, the native reference is the incoming staged checkpoint, while raw spinal controls remain regularized toward zero. A separately configured frame-orientation term has weight 0.25 when the required frame observations are supplied; it is inactive in the center-only comparisons. Inter-center direction supervision does not observe axial twist.

\begin{table}[t]
\centering\small
\caption{Spine schedule. Counts are attempted optimizer steps, not necessarily accepted updates. The final continuation gives 3,100 total attempts.}
\label{tab:supp-spine-schedule}
\setlength{\tabcolsep}{4pt}
\begin{tabular}{@{}lrr@{}}
\toprule
Stage & Attempts & Initial learning rate\\
\midrule
Root & 200 & $10^{-2}$\\
Global & 500 & $3\!\times\!10^{-3}$\\
Region & 800 & $10^{-3}$\\
Segment & 1,000 & $5\!\times\!10^{-4}$\\
Polish & 300 & $2\!\times\!10^{-4}$\\
Joint continuation & 300 & $2\!\times\!10^{-4}$\\
\bottomrule
\end{tabular}
\end{table}

The root stage optimizes root pose and translation. In the full-observation configuration, the global stage also permits native shape coefficients to change. Region and local stages then refine regional scales and per-segment parameters. The final joint continuation reopens root pose, translation, region scale, segment residual, and bend together. Thus native bone shape is not frozen throughout every full-observation Spine experiment. It is fixed when the fitted Spine is passed to the surface stage.

Adam steps are guarded by restoring the pre-step state after a rejected candidate and halving the learning rate. Four consecutive safe steps can increase the rate, capped at its initial stage value. The best accepted iterate is retained. Raw spinal controls are projected onto cumulative hard bounds: $\pm0.02$ rad for bend, region-specific log-scale intervals of $\pm0.08/\pm0.08/\pm0.04/\pm0.04$, and segment-specific residual intervals of $\pm1$--$4$ mm. Residuals additionally satisfy the eligible-group zero-sum constraint.

\paragraph{Partial observations.}
The evidence-masked branch removes native-shape and twist updates. Residual centering uses only eligible visible sub-arcs. Stages that optimize regional scale additionally activate a relative regional arc-length term with weight $0.0024151892$, requiring an eligible within-region sub-arc of at least two consecutive observed segments. This term is inactive in the other stages. Shared regional scales can still extrapolate changes to unobserved geometry. Consequently, masking prevents unsupported local fitting but does not imply that every unobserved vertex remains fixed.

\subsection{Bone-anchored skin fitting}
\label{sec:supp-skin-registration}
The retrospective skin experiment uses the original four training levels $\mathrm{T12}$, $\mathrm{L2}$, $\mathrm{L4}$, and $\mathrm{L5}$. A virtual marker $j$ is attached to a fixed triangle $f_j$ of the MHR topology with barycentric weights $\alpha_{jr}$ on its vertices $v_{f_{jr}}$:
\begin{equation}
 p_j(V)=\sum_{r=1}^{3}\alpha_{jr}v_{f_{jr}},\qquad
 \alpha_{jr}\geq0,\quad\sum_r\alpha_{jr}=1.
\end{equation}
The marker is not reassigned to a nearest vertex in each record. Its longitudinal offset is measured along the world RAS-Z axis relative to the CT-derived center of its associated vertebra.

\paragraph{Frozen marker-height reference.}
The reference offsets and tolerances are estimated once on the external whole-body CT cohort Healthy-Total-Body-CTs~\cite{selfridge2023healthy}, pooling all of its body shapes, and then frozen. For each marker, its expected position relative to its vertebra is a population confidence ellipse $(\mu_j,\tau_j)$: $\mu_j$ is the population mean height offset and $\tau_j$ is a nested leave-one-out 90th-percentile absolute-error tolerance. Table~\ref{tab:supp-marker-prior} gives the values used for the four training levels.

\begin{table}[t]
\centering\small
\caption{Frozen marker-height reference, in millimeters. The loss dead-zone half-width is $\tau_j/2$.}
\label{tab:supp-marker-prior}
\begin{tabular}{@{}lrr@{}}
\toprule
Level & $\mu_j$ & $\tau_j$\\
\midrule
T12 & 4.282 & 22.251\\
L2 & 3.907 & 27.700\\
L4 & 1.597 & 23.488\\
L5 & 0.048 & 24.126\\
\bottomrule
\end{tabular}
\end{table}

Let $\mathcal M$ be the admitted markers, $p_{j,z}$ the marker height, $\hat c_{j,z}$ the CT center height of its vertebra, $r_j=p_{j,z}-\hat c_{j,z}$, and $h_j=\tau_j/2$. The marker term is
\begin{equation}
\begin{aligned}
 u_j&=\max(0,|r_j-\mu_j|-h_j)/h_j,\\
 L_{\mathrm{height}}&=|\mathcal M|^{-1}\sum_{j\in\mathcal M}\rho(u_j),
\end{aligned}
\label{eq:supp-marker-loss}
\end{equation}
where $\rho(u)=u^2/2$ for $0\leq u\leq1$ and $\rho(u)=u-1/2$ otherwise. A marker inside the dead zone contributes no gradient. The marker-spacing term constrains relative admitted heights and is invariant to a shared translation. Pelvic anchors provide a separate placement constraint.

For admitted training markers in head-to-foot order, define $b_j=\hat c_{j,z}+\mu_j$. For each consecutive admitted pair $(j,k)$ in the set $\mathcal P$, let $s_{jk}=(p_{j,z}-p_{k,z})-(b_j-b_k)$ and $a_{jk}=\tau_j+\tau_k$. The implemented spacing loss is
\begin{equation}
 L_{\mathrm{spacing}}=\frac{1}{|\mathcal P|}
 \sum_{(j,k)\in\mathcal P}\rho\!\left(
 \frac{\max(0,|s_{jk}|-a_{jk})}{a_{jk}}\right).
\end{equation}
It is zero with fewer than two admitted markers; consecutive refers to the admitted ordered list, not necessarily adjacent vertebrae. Optional left/right hip and sacrum skin markers enter the pelvic term $L_{\mathrm{pelvic}}$ through the same half-$\tau$ dead-zone height loss as Eq.~\eqref{eq:supp-marker-loss}, relative to authenticated complete/interior CT bone centroids. Missing admissible pelvic evidence disables the corresponding term.

For observed surface points $x_i$ with weights $w_i$, model skin vertices $V$, associated triangles $T_{a(i)}(V)$, and point-to-triangle distance $d$, the surface term is
\begin{equation}
 L_{\mathrm{surface}}=
 \frac{\sum_i w_i d^2(x_i,T_{a(i)}(V))}{(10\,\mathrm{mm})^2\sum_i w_i}.
\end{equation}
Associations are refreshed during fitting. The complete objective is
\begin{equation}
\begin{split}
 L_{\mathrm{skin}}={}&L_{\mathrm{surface}}+10L_{\mathrm{height}}
 +2L_{\mathrm{spacing}}\\
 &+2L_{\mathrm{pelvic}}+L_{\mathrm{prior}}+0.1L_{\mathrm{geometry}}.
\end{split}
\end{equation}
Shape, anatomical-scale, and pose priors have weights 0.01, 0.1, and 0.1. Scale and pose deviations are normalized by 0.15 and $5^\circ$, respectively.

Writing $\beta_0,a_0,u_0$ for the immutable corrected input, the prior is
\begin{equation}
\begin{split}
 L_{\mathrm{prior}}={}&0.01\operatorname{mean}[(\beta-\beta_0)^2]\\
 &+0.1\operatorname{mean}[(a-a_0)^2]/0.15^2\\
 &+0.1\operatorname{mean}[(u-u_0)^2]/(5\pi/180)^2.
\end{split}
\end{equation}
Here $a$ denotes the stored anatomical-scale coordinates and $u$ the active MHR pose coordinates. The soft geometry term anticipates adjacent-normal degradation on a fixed trunk-plus-halo domain. For adjacent face pairs $e$, let $c_e^0$ and $c_e(V)$ be the reference and candidate normal cosines after removing candidate rigid/scale placement, then
\begin{equation}
 L_{\mathrm{geometry}}=
 \left[\max_e\max\left(0,\frac{c_e^0-c_e(V)-0.35}{0.15}\right)\right]^2.
\end{equation}
This penalty is separate from the hard acceptance guard below.

\paragraph{Active parameters and schedule.}
The full skin profile allows 160 rigid attempts followed by eight cycles of 40 anatomy, 60 shape, and 20 joint-block attempts, for at most 1,120 gradient attempts. It updates the first 20 of 45 skin shape coefficients, an observable subspace of 28 anatomical-scale coordinates, 18 trunk-pose coordinates, and bounded rigid placement according to the active block. Anatomical-scale observability is estimated by finite differences. The nominal step size is 0.05, with up to 12 backtracking trials and a relative stopping tolerance of $10^{-4}$ over a ten-step window.

The geometric guard uses a fixed reference, principal-stretch limits $[0.5,1.6]$, anisotropy at most 2.5, minimum area ratio 0.25, neighboring log-stretch difference at most 0.4, and adjacent-normal cosine drop at most 0.5.

Parameter projections are relative to the immutable corrected initializer, not a moving stage reference. Shape coefficients are clipped to $[-10,10]$. Scale displacement is projected into the observable basis, with Euclidean norm at most 0.5 and absolute component change at most 0.15. The active pose-displacement norm is at most $5^\circ$, with native coordinate bounds also enforced. Rigid rotation and translation norms are capped at $5^\circ$ and 30 mm, and relative world-scale change at 0.05.

\subsection{Supine deformation and anterior evidence}
\label{sec:supp-supine}
Table contact flattens the observed posterior surface, which does not reflect intrinsic body shape. The anterior-driven shape refit therefore weights chest-side evidence preferentially, limits per-step surface motion, and keeps the posterior contact residual out of the identity coefficients. The physical trust region on per-step motion lowers the skin error from 23.26 to 16.88\,mm, and the anterior-driven refit from a population initialization further reduces it to 4.57\,mm.

\section{AnaForge Construction and Evaluation Protocols}
\label{sec:supp-protocols}

\subsection{Dataset construction and record status}
AnaForge combines CT-derived observations with registered model parameters. Its large-scale construction inventory is drawn from the 9{,}262 collected AbdomenAtlas and TotalSegmentator scans~\cite{li2025abdomenatlas,skelxmethod_totalseg}.

Each record distinguishes measured centers and body surfaces from fitted skeletons and MHR surfaces. Native bone geometry is inherited, and model-driven surface transport is transferred geometry rather than a direct CT measurement. Observation and usability masks remain available to downstream learning. Figure~\ref{fig:supp-paired-record} illustrates one paired record: the CT section with segmentation masks, the measured CT anatomy, and the registered MHR skin overlaid on the CT reference.

\IfFileExists{pics/paired_ct_mhr.pdf}{%
\begin{figure*}[!t]
\centering
\includegraphics[width=\textwidth]{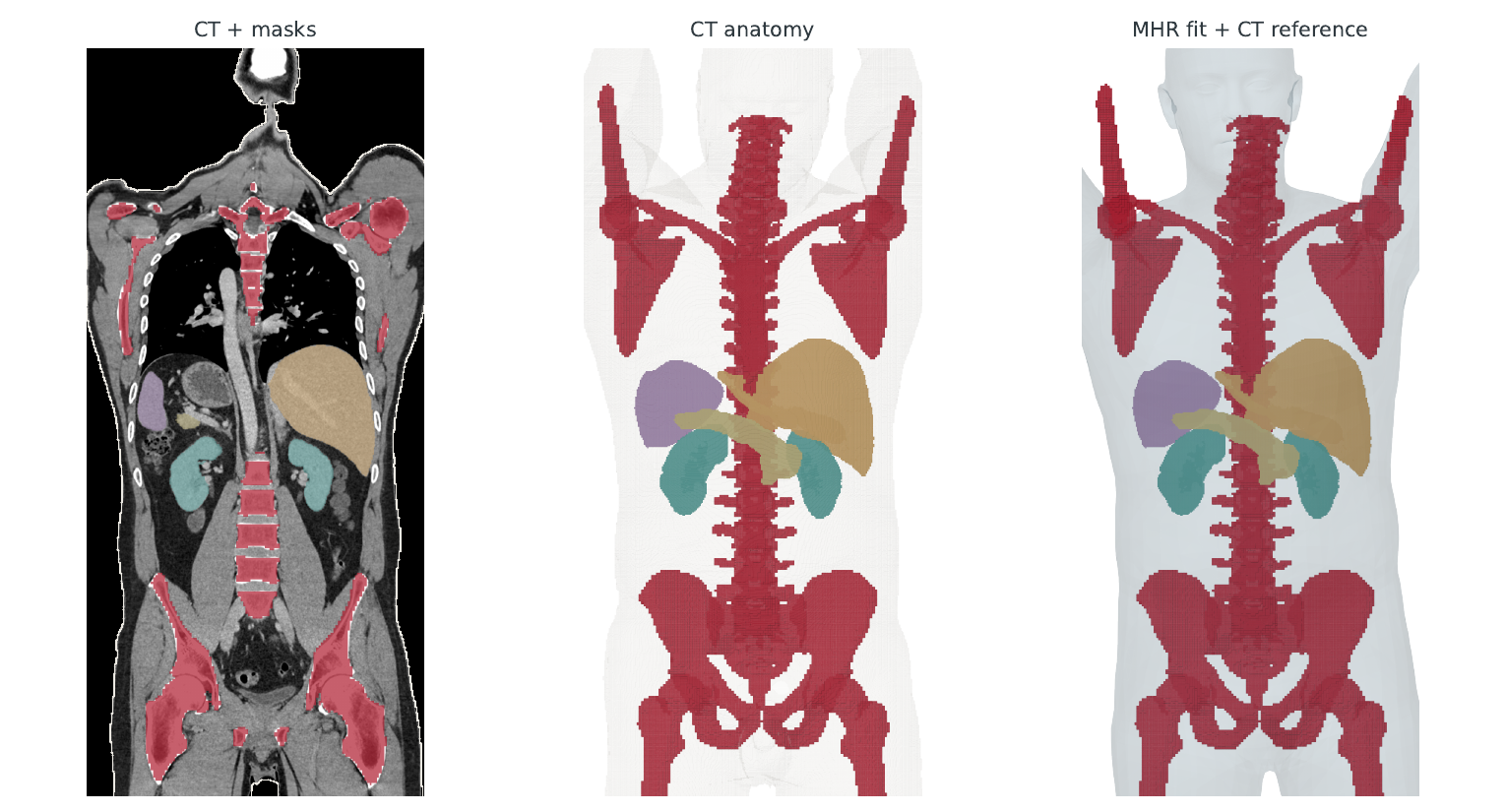}
\caption{\textbf{A paired AnaForge record.} Left: coronal CT section with segmentation masks. Middle: CT-derived anatomy, i.e., the measured skeleton and organs. Right: registered MHR skin fit overlaid on the CT reference. Skin is fitted to the surface while the measured vertebrae stay fixed, as described in Section~\ref{sec:supp-skin-registration}.}
\label{fig:supp-paired-record}
\end{figure*}
}{}

Surface targets may include segmentation-derived repairs and inferred closure near missing support; these are distinct from directly supported CT boundary samples and from the held-out points used for quantitative surface scoring.

\begin{table}[t]
\centering\small
\caption{Frozen assembly accounting. Test records are reserved and not evaluated here.}
\label{tab:supp-assembly}
\setlength{\tabcolsep}{4pt}
\begin{tabular}{@{}lrr@{}}
\toprule
Status & Training & Validation\\
\midrule
Extracted & 3,750 & 507\\
Metadata-blocked & 95 & 10\\
Extraction failed & 33 & 4\\
Surface-usable among extracted & 3,403 & 453\\
Surface-unusable among extracted & 347 & 54\\
\bottomrule
\end{tabular}
\end{table}

The production inventory partitions into 4,871 completed, 914 failed, 780 ready but unattempted, 204 priority cases not attempted, and 2,493 blocked cases, summing to 9,262. The assembly ledger associated with the 4,871 completed entries contains 4,257 extracted non-test records, 472 test-reserved entries, 105 metadata blockers, and 37 extraction failures. The nominal 4,729-record count is $4{,}257+472$ and covers extracted and test-reserved records; surface-usable records are the subset in Table~\ref{tab:supp-assembly}.

\subsection{Separate cohorts and splits}
The registration and learned-model evaluations use distinct protocols. Spine cohorts comprise 24 AbdomenAtlas development cases, 24 TotalSegmentator calibration cases, 22 TotalSegmentator internal held-out cases, and 100 AbdomenAtlas external cases. These four case lists are disjoint and contain 170 cases in total.

The skin split selects 926 cases from the 9,262-case construction pool, leaving 8,336 non-test cases. Allocation is stratified by reliable bone coverage, body size, and missing vertebral levels, using an L3 cross-sectional body-size proxy and source priority groups. Largest-remainder (Hamilton) allocation, seed 20261102, and within-stratum hash-based ordering fix the selection. This is a retrospective frozen evaluation whose history includes five development and eight validation cases used previously.

The learned-model pools contain 3,750 training records, 507 validation records, and 472 reserved test entries. Model selection is described in Sec.~\ref{sec:supp-learning}. No learned-model held-out evaluation on the 472 reserved entries is reported here.

\paragraph{Skin evaluation flow.}
Of the 926 selected cases, 351 are blocked upstream and 575 have prepared executable inputs. Upstream blockers comprise 236 cases without an indexed Spine result, 34 without ready fit preparation, 80 without sealed executable inputs, and one without local evidence. Standard localization admits 562 corrected initializers and rejects 13 cases. The skin pipeline stages are labeled B0--B7 (Table~\ref{tab:supp-skin-stages}). B0 and B1, the single-view and similarity-aligned initializers, are assessable in 447 cases, while B2, the corrected initializer, has 575 completed cases. Denominators are method-specific.

\subsection{Metrics and statistical units}
\label{sec:supp-metrics}
\paragraph{Spine metrics.}
For each case, center error is the Euclidean distance between a fitted center and its CT-derived target. Segment-length error is the absolute difference between adjacent-center distances, and segment-direction error is the angle between adjacent-center vectors. A segment requires both endpoints to be active. The reported cohort ``maximum'' center statistic is the mean of per-case maximum errors. Segment direction is not a full vertebral-frame orientation.

\paragraph{Surface and sliding metrics.}
Surface evaluation uses held-out CT points and their distances to visible trunk model triangles. Within each case, we compute the root-mean-square (RMS) of one-sided point-to-triangle distances, consistent with the squared-distance fitting objective; the reported CT-to-skin RMS distance averages these per-case values across cases.

For evaluation markers admitted at $\mathrm{L1}$ and/or $\mathrm{L3}$, the case-level height residual is
\begin{equation}
 e_i^{\mathrm{slide}}=\frac{1}{|\mathcal H_i|}
 \sum_{j\in\mathcal H_i}
 |p_{ij,z}-\hat c_{ij,z}-\mu_j|.
\label{eq:supp-slide-metric}
\end{equation}
Here $\mathcal H_i\subseteq\{\mathrm{L1},\mathrm{L3}\}$ is the set of admitted evaluation levels of case $i$ (a case need not contain both), $p_{ij,z}$ the height of the associated skin marker, $\hat c_{ij,z}$ the CT center height of vertebra $j$, and $\mu_j$ the frozen reference offset of Sec.~\ref{sec:supp-skin-registration}. These markers are excluded from the Skin fitting objective but may have been used by upstream Spine fitting. The metric is a prior-adjusted height residual, not an annotated skin-landmark error.

\paragraph{Aggregation and uncertainty.}
Spine development contrasts use 50,000 case-level paired percentile bootstrap samples with seed 20260913; partial-observation and held-out contrasts use 50,000 with seed 20260916. Skin release summaries use 1,000 case-level resamples with seed 20261102. Differences are computed within matched cases before aggregation, and each contrast reports its actual pair count. The resampling unit is a case.

\paragraph{Quality gates.}
The held-out Spine absolute gate requires case-mean center error at most 5 mm and case-maximum center error at most 15 mm. Skin technical checks include finite native parameters, consistent scale decoding, fixed topology, and native mesh/joint replay within 0.002 mm. The common Skin quality criterion additionally requires geometry safety, case-mean surface distance at most 20 mm, and within-case P95 distance at most 60 mm. These are engineering acceptance criteria, not clinical diagnostic thresholds.

\paragraph{Partial-observation comparisons.}
Artificial masks retain cranial, middle, or caudal contiguous spans of 8, 10, or 12 levels, together with a full 17-level setting. Each partial fit is compared to a same-case full-observation fit, with both scored on the same visible mask. Noninferiority requires the upper 95\% confidence bound of partial-minus-full error to be at most 1 mm for centers, 0.5 mm for lengths, and $1^\circ$ for directions. Ten masks and three metrics give 30 cohort-level checks. This test evaluates non-degradation on observed levels, not prediction of withheld anatomy.

The exact spans are T1--T12, T3--L2, and T6--L5 for the 12-level masks; T1--T10, T4--L1, and T8--L5 for the 10-level masks; and T1--T8, T5--T12, and T10--L5 for the 8-level masks, in cranial/middle/caudal order. The full setting is T1--L5. These spans are defined on the 17-level scoring chain, not the 18-level editable model chain.

\section{Additional Registration Experiments}
\label{sec:supp-registration-experiments}
\label{sec:supp-ablation}

\subsection{Representation capacity and optimization strategy}
The 24-case AbdomenAtlas development cohort supports two distinct checks: increasing the native representation's optimization budget, and varying the optimization path of the articulated representation. Table~\ref{tab:supp-budget-path} summarizes both. Increasing native SKEL's budget from standard to fourfold reduces center error from 6.369 to 5.936 mm, while staged SKEL-X with joint continuation reaches 3.742 mm. This is empirical evidence under the tested optimizer.

\begin{table}[t]
\centering\small
\caption{Development-set representation and optimization-path comparisons. All errors are case-equal means in mm. Max denotes the mean of per-case maximum center errors. The two panels are separate experiments on the same 24 cases. Local, Pose, and Joint denote 300-step continuations after the staged schedule that update local segment parameters, pose, or all spinal parameters together.}
\label{tab:supp-budget-path}
\setlength{\tabcolsep}{3pt}
\begin{tabular}{@{}lrr@{}}
\toprule
Configuration & Center & Max\\
\midrule
Native standard & 6.369 & 15.055\\
Native $2\times$ budget & 5.974 & 13.881\\
Native $4\times$ budget & 5.936 & 13.762\\
Native joint, 3,100 steps & 5.944 & 13.775\\
SKEL-X staged + joint & 3.742 & 9.359\\
\midrule
SKEL-X staged only & 4.072 & 9.532\\
Staged + local 300 & 4.072 & 9.532\\
Staged + pose 300 & 4.045 & 9.608\\
Staged + joint 300 & 3.742 & 9.359\\
Joint 3,100 from scratch & 7.178 & 16.535\\
\bottomrule
\end{tabular}
\end{table}

The optimization-path experiment contains five arms and 120 completed case-arm cells. Its prespecified joint-minus-local contrast is $-0.329$ mm in center error (95\% confidence interval, CI, $[-0.508,-0.173]$) and $-0.064$ mm in segment-length error ($[-0.104,-0.028]$). From-scratch joint fitting is worse despite the same total step budget. The benefit therefore depends on the staged initialization and the final joint update, rather than on opening all parameters from the start.

\subsection{Parameter ablations and synthetic recovery}
\paragraph{Parameter groups.}
Region, residual, and bend denote the regional-scale, segment-residual, and bend parameter groups of the spine (Sec.~\ref{sec:supp-loss}); root reopening denotes releasing root pose and translation in the final continuation. Table~\ref{tab:supp-spine-ablation} reports complementary metrics for the development ablations. Removing regional scale increases regional arc error by 3.926 mm, removing segment residuals increases segment-length error by 0.558 mm, and removing bend increases segment-direction error by $0.761^\circ$.

\begin{table}[t]
\centering\small
\caption{Spine parameter-group ablation on 24 development cases. Center, segment length, and regional arc errors are in mm; direction is in degrees.}
\label{tab:supp-spine-ablation}
\setlength{\tabcolsep}{3pt}
\begin{tabular}{@{}lrrrr@{}}
\toprule
Configuration & Center & Length & Arc & Dir.\\
\midrule
Full & 3.742 & 1.579 & 5.099 & 8.236\\
No region & 5.274 & 2.272 & 9.026 & 8.346\\
No residual & 4.322 & 2.136 & 5.283 & 8.251\\
No bend & 4.104 & 1.619 & 5.016 & 8.997\\
No root reopening & 4.072 & 1.643 & 5.330 & 8.249\\
Region only & 4.634 & 2.125 & 5.211 & 8.985\\
\bottomrule
\end{tabular}
\end{table}

Center-error increases for removing region, residual, bend, and root reopening are 1.532, 0.580, 0.362, and 0.329 mm, respectively. Their paired 95\% intervals are $[1.087,2.022]$, $[0.446,0.727]$, $[0.194,0.473]$, and $[0.174,0.509]$. Center-only supervision freezes twist. Accordingly, region-plus-residual equals the no-bend arm, and region-plus-residual-plus-bend and the no-twist control equal the full arm.

\paragraph{Synthetic recovery.}
Two synthetic protocols separate isolated parameter recovery from joint geometric fitting. The isolated protocol contains 13 cells covering positive and negative regional, residual, bend, and root perturbations, a missing-center condition, center-only twist freezing, and twist with an explicit local frame. The joint protocol adds two combined-perturbation conditions, yielding 15 cells. Both protocols satisfy their execution and scientific criteria: isolated recovery in the former and geometric recovery in the latter.

\begin{table}[t]
\centering\small
\caption{Synthetic recovery and coordinate-change diagnostics. Coordinate agreement concerns recovered local parameters, not just output geometry.}
\label{tab:supp-synthetic}
\setlength{\tabcolsep}{3pt}
\begin{tabular}{@{}lrr@{}}
\toprule
Check & Isolated & Joint\\
\midrule
Completed cells & 13/13 & 15/15\\
Protocol scientific criterion & Pass & Pass\\
World-pair local-parameter criterion & Pass & Not required\\
Largest paired bend difference (rad) & 0.000330 & 0.002004\\
\bottomrule
\end{tabular}
\end{table}

The isolated world-coordinate variants satisfy the local-parameter agreement criterion. Joint fitting reaches the geometric criterion but does not satisfy the same local-parameter agreement diagnostic (Table~\ref{tab:supp-synthetic}). Thus the experiment supports controlled isolated recovery and joint geometric fitting, not uniqueness of all jointly estimated parameters. A center-only twist perturbation is intentionally unrecoverable without a frame observation.

\subsection{Held-out registration and incomplete observations}
\label{sec:supp-native}
\label{sec:supp-single}
The held-out full-observation comparison uses a native 3,100-step joint arm and a staged SKEL-X arm with a 300-step joint continuation after 2,800 staged attempts. Both receive the same CT targets and visibility masks, and both use 3,100 total optimizer attempts. Table~\ref{tab:supp-heldout} reports absolute errors and case-level uncertainty. The SKEL-X TotalSegmentator center interval is $[3.42,4.42]$ mm under the frozen bootstrap calculation.

\begin{table}[t]
\centering\small
\caption{Full-observation held-out registration. Center and segment length are in mm; direction is in degrees. Intervals are case-bootstrap 95\% intervals for mean center error. Max is the mean of per-case maximum center errors.}
\label{tab:supp-heldout}
\setlength{\tabcolsep}{2pt}
\footnotesize
\begin{tabular}{@{}llrrrr@{}}
\toprule
Cohort & Method & Center [95\% CI] & Max & Length & Dir.\\
\midrule
TotalSeg. & Native & 5.843 [4.797,7.116] & 12.72 & 2.279 & 9.340\\
($n=22$) & SKEL-X & 3.881 [3.42,4.42] & 8.77 & 1.535 & 8.707\\
AbdomenAtlas & Native & 5.385 [4.932,5.895] & 11.25 & 2.311 & 9.156\\
($n=100$) & SKEL-X & 3.544 [3.252,3.874] & 7.89 & 1.458 & 8.522\\
\bottomrule
\end{tabular}
\end{table}

The paired center differences are $-1.962$ mm ($[-2.407,-1.575]$) and $-1.841$ mm ($[-2.054,-1.645]$), respectively. All 22 and 100 cases improve, while 18/22 and 86/100 pass the separate absolute-quality gate. The corresponding development and calibration confirmations yield center differences of $-2.201$ mm ($n=24$, CI $[-2.752,-1.703]$) and $-2.001$ mm ($n=24$, CI $[-2.482,-1.580]$), with 19/24 and 20/24 absolute passes.

\paragraph{Artificial truncation.}
The ten-mask protocol in Sec.~\ref{sec:supp-metrics} produces 240 artificial-mask cells on development, 240 on calibration, 220 on internal held-out, and 1,000 on external held-out cases. Each cohort passes all 30 aggregate noninferiority checks. The largest upper bound for segment-length degradation occurs for the caudal ten-level mask in each cohort:

\begin{table}[t]
\centering\small
\caption{Caudal ten-level partial-minus-full segment-length error, scored on the same observed mask. Each upper confidence bound is below the 0.5-mm noninferiority margin.}
\label{tab:supp-partial}
\begin{tabular}{@{}lrr@{}}
\toprule
Cohort & Difference (mm) & 95\% CI\\
\midrule
Development, $n=24$ & 0.070 & $[-0.094,0.214]$\\
Calibration, $n=24$ & 0.032 & $[-0.069,0.132]$\\
Internal, $n=22$ & 0.059 & $[-0.105,0.228]$\\
External, $n=100$ & 0.064 & $[0.003,0.128]$\\
\bottomrule
\end{tabular}
\end{table}

Table~\ref{tab:supp-partial-envelope} additionally reports the largest upper confidence bound across the nine genuinely partial masks for each metric. Every bound is below its prespecified margin; the full 17-level comparison, whose difference is zero by construction, is excluded from this envelope.

\begin{table}[t]
\centering\small
\caption{Largest partial-minus-full upper 95\% confidence bound across nine partial masks. Parentheses identify the attaining mask: C and M denote caudal and middle spans, and the number is the count of visible levels. Dev24, Calibration24, Internal22, and External100 are the four cohorts of Sec.~\ref{sec:supp-protocols}. Center and length are mm, direction is degrees.}
\label{tab:supp-partial-envelope}
\setlength{\tabcolsep}{3pt}
\begin{tabular}{@{}lrrr@{}}
\toprule
Cohort & Center & Length & Direction\\
\midrule
Dev24 & $-0.120$ (M12) & 0.214 (C10) & $-0.196$ (M8)\\
Calibration24 & $-0.352$ (M12) & 0.132 (C10) & $-0.106$ (M8)\\
Internal22 & $-0.200$ (M12) & 0.228 (C10) & $-0.074$ (M8)\\
External100 & $-0.214$ (M12) & 0.128 (C10) & $-0.199$ (M12)\\
\midrule
Margin & 1.000 & 0.500 & 1.000\\
\bottomrule
\end{tabular}
\end{table}

An earlier development configuration gave a caudal ten-level difference of $0.590$ mm (CI $[0.415,0.743]$), failing the same margin. The later evidence-masked regional configuration yields the development entry in Table~\ref{tab:supp-partial}. Under the later cranial ten-level mask, the development segment difference is instead $-0.576$ mm (CI $[-0.759,-0.389]$).

\paragraph{Real partial scans.}
Real-partial settings are evaluated separately from full-observation and artificial-mask settings. The internal cohort has mean center, direction, and segment-length errors of 10.295 mm, $14.754^\circ$, and 4.012 mm. The external cohort has 9.279 mm, $15.268^\circ$, and 3.947 mm. External center errors are 8.892, 10.555, and 8.403 mm in the 8--9, 10--11, and 12--16 visible-level strata ($n=34/33/33$). They are not paired comparisons with the full-observation table.

\subsection{Skin anchoring, sensitivity, and failure analysis}
\paragraph{Stages and denominators.}
Table~\ref{tab:supp-skin-stages} retains the fixed 926-case denominator and each method's completed subset. B0 and B1 are the single-view and similarity-aligned initializers. B2 is the corrected initializer; B3 adds rigid and scale fitting. B4 fits shape and placement without local anatomical scale/pose updates, B5 releases the full parameter capacity without marker-related loss terms, and B6 is the anchored configuration. B7 applies further refinement to a B6 state.

\begin{table}[t]
\centering\small
\caption{Retrospective skin results over a fixed 926-case inventory. Success is technical completion, Quality is the common engineering gate, and Surface is the per-case RMS distance averaged over each method's successful cases, in mm.}
\label{tab:supp-skin-stages}
\setlength{\tabcolsep}{3pt}
\begin{tabular}{@{}llrrr@{}}
\toprule
ID & Configuration & Success & Quality & Surface\\
\midrule
B0 & Single-view initializer & 447 & 0 & 3486.419\\
B1 & Similarity alignment & 447 & 0 & 111.116\\
B2 & Corrected initializer & 575 & 23 & 40.315\\
B3 & Full initializer & 562 & 399 & 16.315\\
B4 & Shape and placement & 562 & 513 & 11.339\\
B5 & All parameters, unanchored & 562 & 450 & 10.360\\
B6 & Anchored (ours) & 562 & 444 & 11.601\\
B7 & Anchored + refinement & 338 & 323 & 10.553\\
\bottomrule
\end{tabular}
\end{table}

B7 additionally has 224 method failures. Its 10.553-mm mean is conditional on 338 successes; the paired difference against B6 on those same cases is $-0.490$ mm. It is not a complete-cohort replacement for B6. B0/B1 have 128 non-assessable prepared cases.

\paragraph{Height alignment versus surface proximity.}
On the 562 B5/B6 pairs, B5 improves surface proximity by 1.241 mm but increases the prior-adjusted marker-height residual. A descriptive reanalysis of the saved final reports uses 561 cases with both held-out levels and one with $\mathrm{L1}$ alone, with identical admitted marker sets across each method pair. B5 and B6 have mean residuals of 25.657 and 14.191 mm and medians of 22.085 and 13.481 mm. The mean paired B5-minus-B6 difference is 11.466 mm, with 444/562 positive differences. A 2,000-resample case bootstrap with seed 20261120 gives CI $[10.417,12.550]$ mm for the mean difference and $[7.47,9.52]$ mm for the median difference of 8.647 mm.

Removing only the vertebral-height term (variant A02 of Table~\ref{tab:supp-skin-ablation}) raises the mean residual to 22.865 mm. Its paired increase over B6 is 8.674 mm (CI $[7.836,9.494]$), with 461/562 positive differences. This supports the role of the height term under the tested configuration, as measured by the prior-adjusted proxy in Eq.~\eqref{eq:supp-slide-metric}.

\paragraph{Component and numerical sensitivity.}
Table~\ref{tab:supp-skin-ablation} reports method-specific matched surface differences. Variant IDs encode the family: A for loss-term ablations, P for parameter freezing, O for optimization changes, G for the geometry term, and S for resampled draws; B6 is the reference. A05 additionally removes marker-dependent localization and is not simply a zero coefficient. A07/A08 require all four original training markers before reducing the admitted set to L2 or L2/L5. O02 removes the observable-subspace projection while retaining 28 scale coordinates. S10/S11 resample the same eligible CT training pool with replacement, assigning 75\% probability mass to $\pm20$-mm height bands; the draw count and held-out points remain fixed.

\begin{table}[t]
\centering\small
\caption{Skin sensitivity versus B6. $\Delta$ is variant-minus-B6 mean per-case RMS surface distance on the matched success subset (mm); negative values indicate better surface proximity, not necessarily less sliding.}
\label{tab:supp-skin-ablation}
\setlength{\tabcolsep}{3pt}
\begin{tabular}{@{}llrr@{}}
\toprule
ID & Change & Pairs & $\Delta$\\
\midrule
A02 & No height term & 562 & $-1.059$\\
A03 & No spacing term & 562 & $+0.0002$\\
A04 & No pelvic term & 561 & $-0.064$\\
A05 & Marker-free downstream fit & 561 & $-0.170$\\
A06 & Uniform tolerance, 20 mm & 561 & $+0.257$\\
A07 & L2 only & 404 & $-0.297$\\
A08 & L2 and L5 & 403 & $-0.382$\\
P01 & Freeze scale & 555 & $-0.374$\\
P02 & Freeze pose & 554 & $+0.061$\\
P03 & Freeze scale and pose & 554 & $-0.108$\\
O01 & Simultaneous optimization & 554 & $+4.551$\\
O02 & Full 28-scale basis & 554 & $-0.269$\\
G01 & No geometry soft term & 554 & $+0.784$\\
S10 & Height-band draws, unanchored & 559 & $-0.893$\\
S11 & Height-band draws, anchored & 557 & $+0.309$\\
\bottomrule
\end{tabular}
\end{table}

A05 has 574 successes overall, of which 561 match B6 successes; A07/A08 additionally exclude 156 marker-dose-ineligible cases each.

\paragraph{Coverage strata.}
Among B6 successes, surface means are 10.583 mm for fewer than ten reliable bones ($n=267$), 11.368 mm for 10--12 ($n=162$), 13.870 mm for 13--16 ($n=62$), and 14.098 mm for 17 ($n=70$). One further successful case has unknown coverage. These strata are descriptive, not a causal comparison of adding bones. The common quality gate passes 444 of 926 selected cases, or 444 of 562 completed fits.

Table~\ref{tab:supp-skin-strata} adds inventory, completion, and quality counts to the coverage and body-size summaries. Body-size strata use the frozen L3 proxy; unknown size is retained as its own stratum.

\begin{table}[t]
\centering\small
\caption{B6 by frozen coverage and body-size strata. $N$ is the selected inventory, $S$ technical successes, $Q$ common quality passes, and Surface the mean per-case RMS over successes (mm).}
\label{tab:supp-skin-strata}
\setlength{\tabcolsep}{4pt}
\begin{tabular}{@{}lrrrr@{}}
\toprule
Stratum & $N$ & $S$ & $Q$ & Surface\\
\midrule
Coverage $<10$ & 521 & 267 & 214 & 10.583\\
Coverage 10--12 & 188 & 162 & 126 & 11.368\\
Coverage 13--16 & 71 & 62 & 47 & 13.870\\
Coverage 17 & 74 & 70 & 56 & 14.098\\
Coverage unknown & 72 & 1 & 1 & 5.830\\
\midrule
Body size small & 119 & 83 & 60 & 12.196\\
Body size medium & 118 & 91 & 66 & 11.362\\
Body size large & 117 & 98 & 83 & 11.832\\
Body size unknown & 572 & 290 & 235 & 11.429\\
\bottomrule
\end{tabular}
\end{table}

\begin{figure*}[t]
\centering
\includegraphics[width=\textwidth]{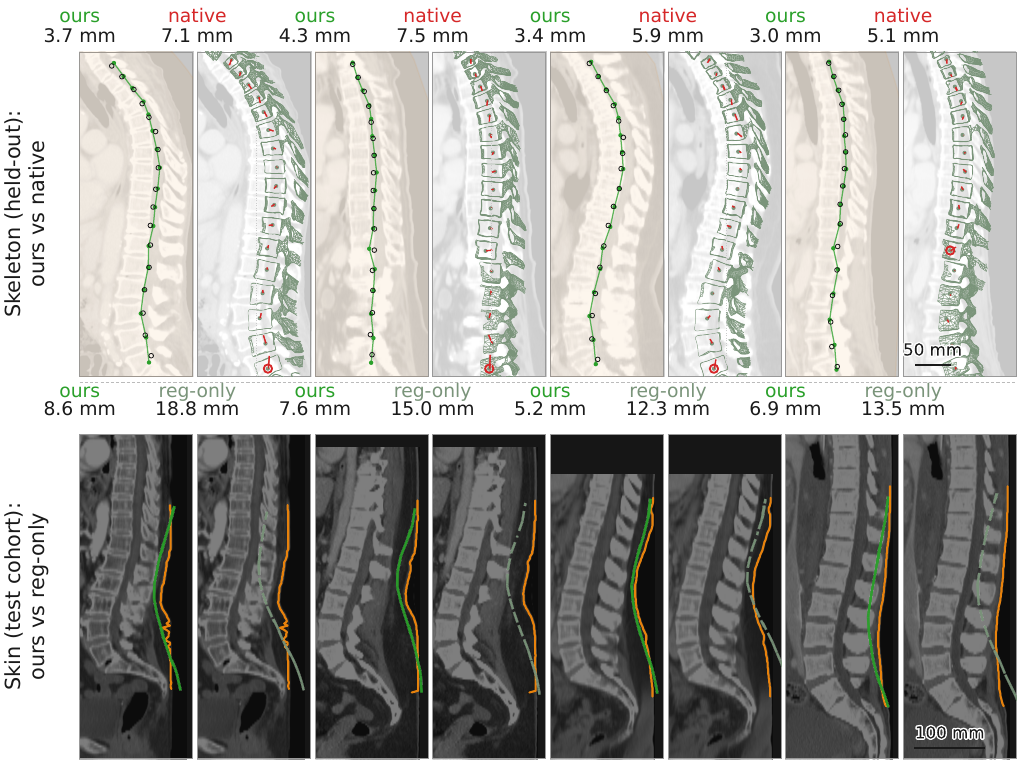}
\caption{\textbf{Qualitative Spine-registration and Skin-fitting examples.} Top row: held-out AbdomenAtlas cases comparing SKEL-X with native SKEL; values are per-case mean vertebral-center errors (mm), and red overlays indicate residuals. Bottom row: Skin cases comparing anchored B6 with register-only fits (B3, the initializer without skin refinement) on the same CT slab; values are saved per-case median one-sided trunk surface distances (mm). Cohort-level results are reported in the corresponding tables.}
\label{fig:supp-atlas-grid}
\end{figure*}

\paragraph{Cross-cohort qualitative examples.}
Figure~\ref{fig:supp-atlas-grid} pairs held-out Spine-registration examples with Skin-stage comparisons.

\paragraph{Single-case component ablation.}
For case \texttt{BDMAP\_00008091}, saved B5, B6 and component-ablation reports are evaluated on the same 2{,}043 surface points (Table~\ref{tab:supp-single-case}). Removing the height term (A02) reduces the mean surface distance from 14.415 to 13.875\,mm but increases the prior-adjusted held-out height residual from 15.331 to 35.703\,mm; removing the pelvic term (A04) raises it to 18.177\,mm. This selected case illustrates the distinction between surface proximity and the height criterion; it is not a cohort estimate. The held-out markers were excluded from the Skin objective but may have been used upstream, and the shared initialization may also contain marker information.

\begin{table}[t]
\centering\small
\caption{Single-case component ablation (\texttt{BDMAP\_00008091}) on 2{,}043 common surface evaluation points. Surface is the mean distance in mm; residual is the prior-adjusted held-out height residual in mm.}
\label{tab:supp-single-case}
\begin{tabular}{@{}llrr@{}}
\toprule
Method & Setting & Surface & Residual\\
\midrule
B5 & Unanchored & 13.641 & 45.033\\
B6 & Anchored (ours) & 14.415 & 15.331\\
A02 & No height term & 13.875 & 35.703\\
A03 & No spacing term & 14.415 & 15.331\\
A04 & No pelvic term & 14.235 & 18.177\\
\bottomrule
\end{tabular}
\end{table}

\section{Identity-conditioned Pose Correctives}
\label{sec:supp-ipc}

\subsection{A residual extension of the frozen model}
Fixed skin transport couples an MHR identity template to the SKEL-X drivers, but does not reproduce the native MHR pose-dependent surface correction. We introduce \emph{Identity-conditioned Pose Correctives} (IPC) to approximate this correction on the SKEL-X rig (the ``own rig'' below). IPC predicts a canonical skin displacement from the current driver rotations and skin identity, then transports that displacement with the existing weights. It leaves the skeleton, driver transforms, binding, and face topology unchanged. IPC is evaluated here separately and is not used in any other result of the paper.

Let $V_i^0(q,\beta)$ denote the base skin vertex, where $q$ specifies the current own-rig configuration and $\beta=\beta_{\mathrm{skin}}$. For frozen weights $w_{ij}$ and reference and current driver rotations $R_j^0,R_j(q)$, define
\begin{equation}
 A_i(q)=\sum_{j=1}^{42}w_{ij}R_j(q)(R_j^0)^\top.
 \label{eq:supp-ipc-transport}
\end{equation}
Given a predicted canonical displacement $r_{\theta,i}$ in meters, the corrected surface is
\begin{equation}
 V_i^{\mathrm{IPC}}(q,\beta)=V_i^0(q,\beta)
              +A_i(q)r_{\theta,i}(q,\beta).
 \label{eq:supp-ipc-forward}
\end{equation}
The operator $A_i$ is the linear part of the frozen skinning map. Translations cancel in a displacement difference and are not applied to the corrective vector. At inference, IPC requires only own-rig rotations and identity; it does not query MHR or solve a teacher pose.

\subsection{Transferring native corrective supervision}
\label{sec:supp-ipc-teacher}
Supervision is generated offline by pairing sampled SKEL-X motions with native MHR configurations. The teacher is native MHR and the student is the SKEL-X rig; both use the same identity vector. For each identity, the student skin template is rebuilt while its reference bones and driver frames are checked for exact invariance. The native MHR model and the student rig are frozen; expression and native scale remain fixed.

\paragraph{Pose pairing.}
A fixed reference and functional-coordinate calibration are shared across the corpus. A two-stage bounded solve fits actual bone directions and functional local rotations, then adds distal world-rotation constraints, with evaluation budgets of 160 and 200, respectively. Independent checks outside the optimizer require supported functional local-rotation and motion-direction errors, raw supported bone-direction errors, and distal wrist world-rotation errors to be at most $5^\circ$. Native parameter-bound violations must not exceed $2\!\times\!10^{-6}$ rad.

These checks establish correspondence under the functional-coordinate protocol, not equivalence of all native joint frames; the largest original-frame rotation errors are $7.366^\circ$ (training) and $7.363^\circ$ (test). Unsupported degrees of freedom, including individual spine-joint equivalence and scapular translation, are excluded, and shoulder and head--neck actions are flagged but retained in the learning set.

\paragraph{Canonical target.}
For a paired native pose $p$, let $B_i(p,\beta)$ be the native pre-skin pose corrective and $p_0$ the shared teacher reference. Let $A_i^{\mathrm{M},0}$ be the native reference skinning differential and $A_i^{\mathrm{X},0}$ the own-rig reference linear operator. The fixed bridge has a linear part $S_\kappa$ that includes coordinate rotation, scale, and unit conversion. The transferred target is
\begin{equation}
\begin{split}
 r_i^*(p,\beta)={}&(A_i^{\mathrm{X},0})^{-1}S_\kappa
 A_i^{\mathrm{M},0}\,\Delta B_i,\\
 \Delta B_i={}&B_i(p,\beta)-B_i(p_0,\beta).
\end{split}
\label{eq:supp-ipc-target}
\end{equation}
The reference operators are checked for conditioning, and native corrective ON/OFF differences are checked against direct application of $B_i$. The target surface is $V_i^0+A_i(q)r_i^*$: an MHR-derived corrective retargeted to the own rig, not the full native MHR surface or measured CT anatomy.

\subsection{Reference-anchored low-rank prediction}
\label{sec:supp-ipc-network}
IPC uses local rotations to avoid conditioning surface deformation on global placement. For a non-root driver $j$ with parent $\pi(j)$, and $\operatorname{vec}$ flattening a matrix to a vector, let
\begin{equation}
\begin{aligned}
 L_j(q)&=R_{\pi(j)}(q)^\top R_j(q),\\
 \phi_j(q)&=\operatorname{vec}\!\left[(L_j^0)^\top
                                (L_j(q)-L_j^0)\right].
\end{aligned}
\label{eq:supp-ipc-features}
\end{equation}
The root contributes nine zeros. Concatenating all 42 blocks gives $\phi\in\mathbb R^{378}$, with $\phi(q_0)=0$ at the own-rig reference. Identity normalization uses the mean $\mu_\beta$ and componentwise standard deviation $\sigma_\beta$ of the 18 unique training identities, rather than their repeated pose observations:
\begin{equation}
 \widetilde\beta=(\beta-\mu_\beta)/\max(\sigma_\beta,1).
\end{equation}
The maximum and division are componentwise.

An encoder $h_\theta$ maps the concatenated 423-dimensional input through a 64-unit linear layer, a SiLU (sigmoid-weighted linear unit) activation, and a 16-unit linear layer. A shared bias-free decoder $D_\theta\in\mathbb R^{(3N_v)\times16}$, with $N_v=18{,}439$, predicts
\begin{equation}
\begin{split}
 r_\theta(q,\beta)=\operatorname{reshape}\bigl\{
 D_\theta\bigl[&h_\theta(\phi(q),\widetilde\beta)\\
              &-h_\theta(0,\widetilde\beta)\bigr]\bigr\}.
\end{split}
\label{eq:supp-ipc-network}
\end{equation}
The model has 913,248 trainable parameters. Subtracting the same-identity reference encoding enforces $r_\theta(q_0,\beta)=0$ for every identity, without a soft anchoring penalty.

Training minimizes posed-space coordinate error rather than untransported canonical error:
\begin{equation}
\begin{aligned}
 e_{n,i}&=10^3 A_i(q_n)
       \bigl(r_{\theta,i}(q_n,\beta_n)-r_{n,i}^*\bigr),\\
 \mathcal L_{\mathrm{IPC}}&=
 \frac{\sum_{n\in\mathcal B}\sum_{i=1}^{N_v}
       \|e_{n,i}\|_2^2}{3|\mathcal B|N_v}.
\end{aligned}
 \label{eq:supp-ipc-loss}
\end{equation}
Here $\mathcal B$ is a minibatch and $10^3$ converts meters to millimeters. All gradients update IPC alone.

\subsection{Corpus, split, and training protocol}
\label{sec:supp-ipc-protocol}
The upstream synthetic motion pool contains 2,700 generated samples, of which 2,694 pass the pairing and payload checks. From this development corpus, a fixed seed-42 selection defines a separate learning split (Table~\ref{tab:supp-ipc-split}). All 2,023 qualified samples from 18 training identities are retained; 50 samples each are selected from two validation and four test identities. The remaining 571 qualified samples are unused in this run. The identities are synthetic MHR shape configurations, not independent patient scans.

\begin{table}[t]
\centering\small
\caption{IPC learning split. Identities and exact action configurations are disjoint between splits; the split is separate from the CT and model splits in Sec.~\ref{sec:supp-protocols}.}
\label{tab:supp-ipc-split}
\setlength{\tabcolsep}{5pt}
\begin{tabular}{@{}lrrr@{}}
\toprule
Split & Samples & Identities & Pose groups\\
\midrule
Training & 2,023 & 18 & 2,015\\
Validation & 50 & 2 & 50\\
Internal test & 50 & 4 & 50\\
\bottomrule
\end{tabular}
\end{table}

\begin{table}[!t]
\centering\small
\caption{IPC errors relative to the transferred corrective teacher, in mm. Both evaluation splits contain 50 samples with identities and exact pose groups absent from training. Max is the largest vertex error over the split.}
\label{tab:supp-ipc-errors}
\setlength{\tabcolsep}{4pt}
\begin{tabular}{@{}llrrr@{}}
\toprule
Split & Surface & Mean & RMS & Max\\
\midrule
Validation & Base & 1.657 & 4.419 & 48.858\\
           & Base + IPC & 0.427 & 0.857 & 16.359\\
\midrule
Internal test & Base & 1.606 & 4.264 & 48.620\\
              & Base + IPC & 0.421 & 0.859 & 11.328\\
\bottomrule
\end{tabular}
\end{table}

\begin{figure*}[!t]
\centering
\includegraphics[width=0.94\textwidth]{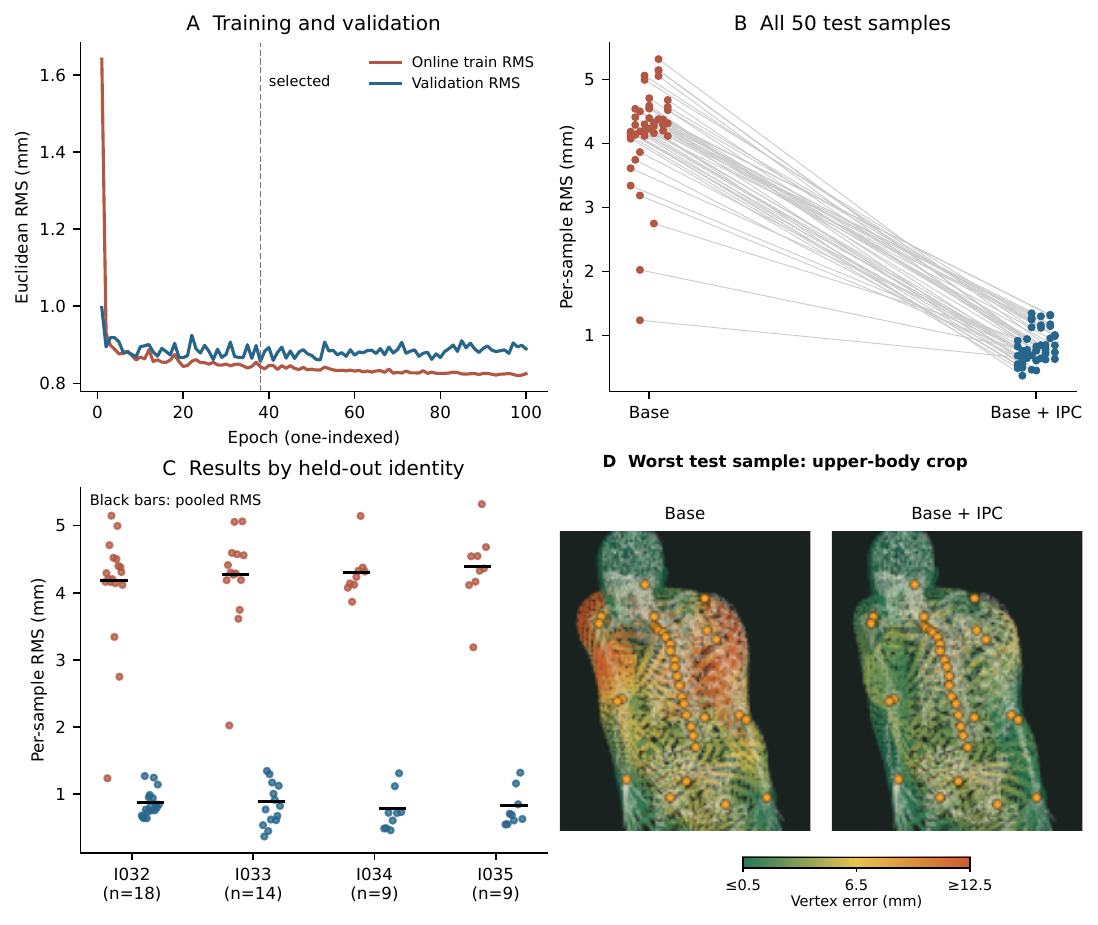}
\caption{\textbf{Training history and internal-test diagnostics for IPC.} (A) Online training RMS, computed as the square root of three times the recorded coordinate-wise training MSE, and pooled validation RMS across 100 epochs; the dashed line marks the selected 38th epoch. Online training values accumulate during minibatch updates and are not a frozen end-of-epoch evaluation. (B) Paired per-sample RMS for all 50 internal-test samples. (C) The same errors by test identity; black bars indicate within-identity pooled RMS, not the mean of sample RMS values. (D) Upper-body crops of the saved oblique rendering of the case with the largest corrected per-sample RMS, I033 with $30^\circ$ trunk flexion; this case also has the largest corrected vertex error in the test set. Colors encode vertex error relative to the transferred teacher target, clipped to 0.5--12.5 mm; the rendering overlays bones and joints.}
\label{fig:ipc-diagnostics}
\end{figure*}

\begin{figure*}[!t]
\centering
\includegraphics[width=0.94\textwidth]{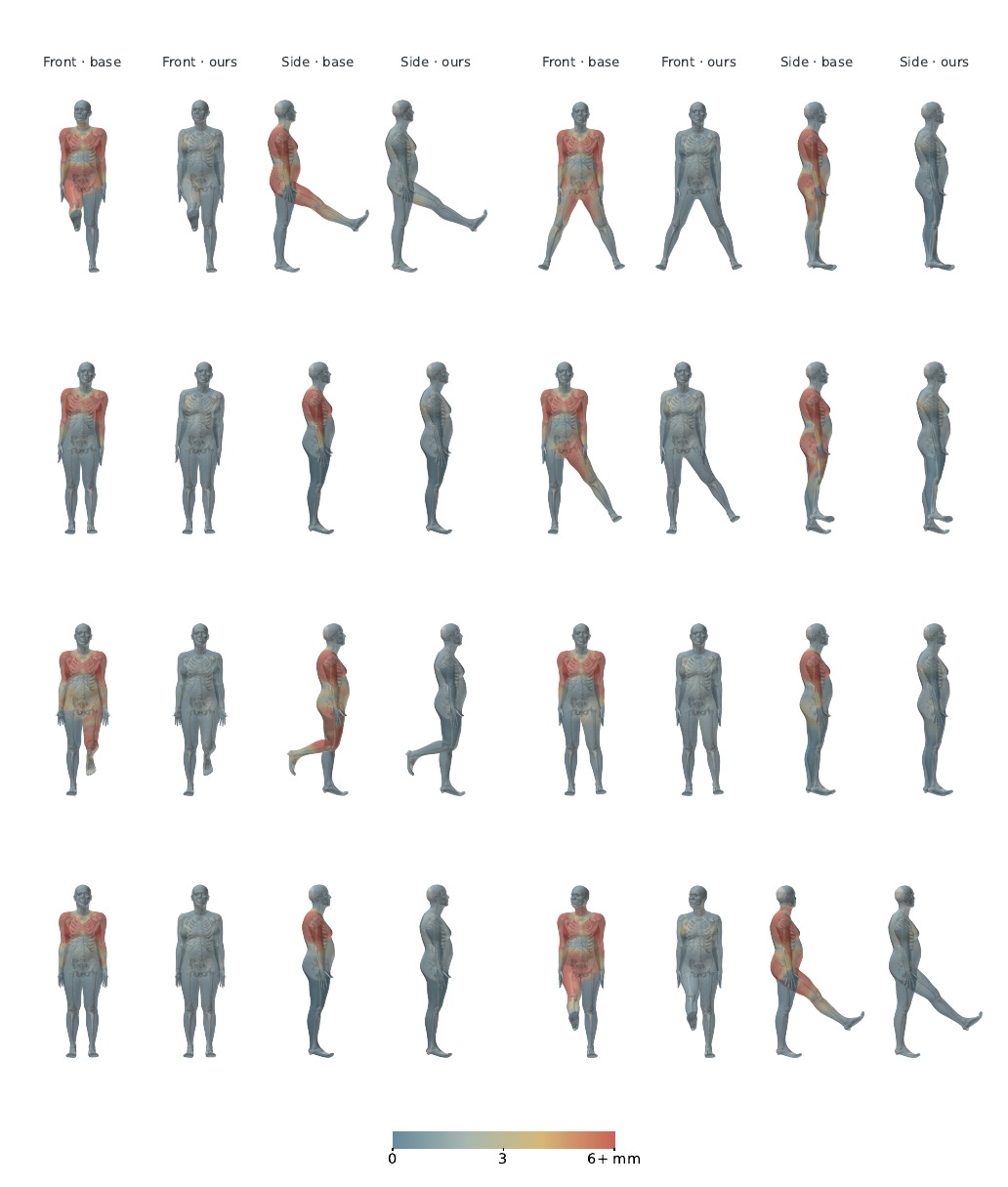}
\caption{\textbf{Identity-conditioned Pose Correctives on selected internal-test samples.} Eight examples show front and side views of the base skin and IPC-corrected skin at a shared physical scale. Color encodes per-vertex Euclidean error relative to the transferred teacher target, with a common 0--6-mm scale and larger errors saturated at 6 mm. Selection favors the largest relative RMS reductions, with at least one example from each of the four test identities.}
\label{fig:teacher-pose-correctives}
\end{figure*}

A pose group identifies an exact action configuration, including joint, motion, side, and amplitude. Both evaluation splits contain new identities and new pose groups relative to training; a new identity at a seen pose, or a new pose at a seen identity, is not evaluated separately. The internal test is drawn from the development-generation pool, not the originally reserved sealed set.

Actions include shoulder, elbow, forearm, hip, knee, ankle, trunk, and head--neck motions. Of the training samples, 84 contain one action, 1,794 two actions, 74 three actions, and 71 four actions. The 45-dimensional identity input varies only in its first 20 shape components; the remaining 25 are zero. Bone shape, scale, and expression are not additional conditioning axes in this experiment.

We trained for 100 epochs on CPU with eight OpenMP threads, minibatches of eight, and Adam with learning rate $10^{-3}$ and weight decay $10^{-6}$. Training order was shuffled with seed 42, and gradient norms were clipped at 10. The rank-16 decoder was initialized with zero-mean Gaussian weights of standard deviation $10^{-4}$. The checkpoint with the lowest validation posed-space RMS was retained: zero-indexed epoch 37, the 38th epoch. Training continued through epoch 99; the selected checkpoint was reloaded before test evaluation. Test samples were evaluated only after checkpoint selection.

\subsection{Internal held-out results}
\label{sec:supp-ipc-results}
Errors compare the baseline or corrected surface with the transferred teacher target using corresponding vertices. The baseline is the same frozen own-rig surface without IPC, so identity, skeleton, pose, and skinning are matched. Table~\ref{tab:supp-ipc-errors} reports the mean Euclidean distance, pooled Euclidean RMS, and maximum over all sample--vertex observations. Each split contributes $50\times18{,}439=921{,}950$ vertex observations; only four identities underlie the test set.

IPC reduced test RMS by 79.86\%, and all 50 test samples improved in per-sample RMS. Corrected per-sample RMS ranged from 0.370 to 1.346 mm, with median 0.758 mm. The largest test error occurred in a $30^\circ$ trunk-flexion example: its RMS decreased from 4.300 to 1.346 mm, but its maximum vertex error remained 11.328 mm. Validation RMS was 0.857 mm at the selected epoch and 0.890 mm at the final epoch, supporting validation-based selection rather than use of the last iterate.

Figure~\ref{fig:ipc-diagnostics} complements the improvement-selected examples with the complete test-sample distribution and a view of the worst corrected-RMS case. The pooled test RMS for the four test identities I032, I033, I034 and I035, respectively, is 4.178, 4.266, 4.301 and 4.393 mm before correction and 0.882, 0.891, 0.790 and 0.827 mm afterwards.

Figure~\ref{fig:teacher-pose-correctives} shows eight selected internal-test examples: the largest relative RMS reduction for each test identity, plus the four largest among the rest.

\subsection{Scope of the corrective evaluation}
IPC approximates a transferred native corrective within the sampled identity and motion domain. The small synthetic identity set, the exact-pose split, and the absence of identity-only and pose-only regimes limit conclusions about new motion families, the full 45-dimensional identity space, bone geometry, scale, and expression; no ablation isolates identity conditioning or rank. The experiment does not evaluate full native-MHR reproduction, CT reconstruction, or collision avoidance: the loss has no contact or self-intersection term, and the reference anchor leaves any static reference mismatch unchanged.

\section{Additional Model Evaluations}
\label{sec:supp-model}
We evaluate the base SKEL-X model through four separate questions: whether explicit edits obey their control contract, whether the learned blocks reconstruct observed configurations independently, whether they complete withheld levels under a shared conditioning frame, and how their observed reconstruction compares with a restricted native SKEL model. The statistical evaluations use the frozen 507-case validation split, on which the latent dimensions and ridge penalties were also selected (Sec.~\ref{sec:supp-learning}); the sealed 472-record test split is not used. Targets are registered configurations, not independent CT landmark or orientation annotations.

\subsection{Explicit control, locality, and decoupling}
\label{sec:supp-control}
\paragraph{Control protocol.}
We evaluated single-level edits at all 18 editable levels, $\mathrm{C7}$--$\mathrm{L5}$, in the frozen reference-pose configuration. The main grid applied translations of $\pm5$ mm along the three world-coordinate axes and rotations of $\pm5^\circ$ about the three local vertebral-frame axes. This gave 216 main edited states. Twelve additional probes exercised two body-shape settings with the first body code set to $-1$ or $+1$. Each edit was compared with the matching body-shape baseline, rather than with a baseline from another body setting. Table~\ref{tab:supp-control-protocol} accounts for all 232 forward calls, including baselines and the independent repeat.

\begin{table}[!ht]
\centering\small
\caption{Forward-control protocol. Each edited state was evaluated at all 18 levels. The 228 edited states yielded 4,104 level-response records; baselines and the repeat are counted separately.}
\label{tab:supp-control-protocol}
\setlength{\tabcolsep}{3pt}
\begin{tabular}{@{}lr@{}}
\toprule
Configuration group & Calls\\
\midrule
18 levels $\times$ 6 axes $\times$ 2 signs & 216\\
Additional probes at body code $\pm1$ & 12\\
Matching mean/$-1$/$+1$ body baselines & 3\\
Independent mean-body baseline repeat & 1\\
\midrule
Total & 232\\
\bottomrule
\end{tabular}
\end{table}

\paragraph{Target response and non-target locality.}
All 232 calls completed with valid measurements. Among the 118 translation states, the largest target-center discrepancy was $8.534\times10^{-14}$ mm; among the 110 rotation states, the largest target-rotation discrepancy was $3.408\times10^{-13}$ degrees. For the 216 main single-level edits, the maximum measured center displacement and rotation change at non-target vertebral levels were both zero. The independent mean-body baseline repeat reproduced the exported geometry and driver arrays exactly.

\paragraph{Skin--bone interventions.}
A separate grid varied the first skin-identity coefficient over $\{-2.5,0,2.5\}$ and the first body-shape code over $\{-1,0,1\}$. The nine combinations were supplemented by one repeat of $(2.5,1)$. All ten calls completed. At zero body code, both nonzero skin-identity settings leave the exported bone vertices, bone faces, and 42 driver transforms unchanged. Conversely, changing body code from zero to $-1$ or $+1$ changes both bone and transported-skin vertices at each tested skin identity, while the largest driver-center and orientation differences remain within numerical precision. Table~\ref{tab:supp-decoupling} lists the mean and maximum of corresponding per-vertex displacement norms for each body-code comparison. An independent repeat of the specified configuration reproduces all five checked bone, driver, and MHR-skin arrays exactly.

\begin{table}[!ht]
\centering\small
\caption{Skin--bone intervention results. Per-comparison response for body-code changes at fixed skin identity (mm, mean/max). At zero body code, nonzero skin-identity settings leave bone vertices, bone faces, and drivers unchanged (2/2); the largest driver-center and orientation changes are $8.882\times10^{-16}$ mm and $3.969\times10^{-15}$$^\circ$; an independent repeat reproduces all five checked arrays exactly (5/5).}
\label{tab:supp-decoupling}
\setlength{\tabcolsep}{3pt}
\begin{tabular}{@{}llrr@{}}
\toprule
Skin code & Body code & Skin mean/max & Bone mean/max\\
\midrule
$-2.5$ & $-1$ & 17.945/53.045 & 13.369/53.448\\
$-2.5$ & $+1$ & 17.949/53.045 & 13.330/53.450\\
$0$ & $-1$ & 17.944/53.045 & 13.369/53.448\\
$0$ & $+1$ & 17.949/53.045 & 13.330/53.450\\
$+2.5$ & $-1$ & 17.944/53.045 & 13.369/53.448\\
$+2.5$ & $+1$ & 17.949/53.045 & 13.330/53.450\\
\bottomrule
\end{tabular}
\end{table}

\subsection{Observed-level reconstruction and factorization}
\label{sec:supp-reconstruction}
\paragraph{Targets, encoding, and metrics.}
The 507 validation records supplied 6,037 valid, supported observations in each of the center and orientation blocks. The learned blocks support $\mathrm{T1}$--$\mathrm{L5}$; $\mathrm{C7}$ was not scored. The locked prior is the shared population prior configuration that SKEL-X uses for $\mathrm{C7}$ and, as a baseline, for every scored level. We evaluated four settings: the locked prior with neither block encoded, center encoding with prior orientation, orientation encoding with prior centers, and joint encoding of the two independent blocks. Center encoding used the frozen 16-dimensional block with ridge penalty 1; orientation encoding used its frozen 16-dimensional block with penalty 0.01. All encoders used the observed levels that were subsequently scored.

Center error is the Euclidean distance in mm between predicted and registered centers. Orientation error is the geodesic frame-angle difference in degrees relative to the registered orientation proxy. For each setting and block, we first averaged eligible level errors within each record, then averaged those record means equally. There were no failed level evaluations.

\begin{table}[t]
\centering\small
\caption{Observed-level reconstruction on 507 validation records. Mean and 95th percentile (P95) summarize the distribution of per-record mean errors, not pooled level errors. Centers are in mm and orientation-proxy errors in degrees.}
\label{tab:supp-factorization}
\setlength{\tabcolsep}{3pt}
\begin{tabular}{@{}lrrrr@{}}
\toprule
& \multicolumn{2}{c}{Center} & \multicolumn{2}{c}{Orientation}\\
Setting & Mean & P95 & Mean & P95\\
\midrule
Locked prior & 10.221 & 26.403 & 3.928 & 7.650\\
Center-only & 0.383 & 0.700 & 3.928 & 7.650\\
Orientation-only & 10.221 & 26.403 & 0.341 & 0.569\\
Joint & 0.383 & 0.700 & 0.341 & 0.569\\
\bottomrule
\end{tabular}
\end{table}

\paragraph{Reconstruction behavior.}
Table~\ref{tab:supp-factorization} shows that encoding either block changes its corresponding error while leaving the other block at the prior value. Joint encoding reproduces the same center result as center-only encoding and the same orientation result as orientation-only encoding, consistent with the independent construction rather than an additional joint-model gain. For joint encoding, the median per-record errors were 0.347 mm and $0.316^\circ$; the largest per-record mean errors were 1.903 mm and $1.753^\circ$. These are reconstruction-capacity measurements: scoring levels are visible to the encoder, and the prior does not receive the same case-specific information.

\paragraph{Per-record error distributions.}
Figure~\ref{fig:supp-reconstruction-ecdf} shows empirical cumulative distributions of per-record mean center and orientation-proxy errors over all 507 validation records. Curves coincide where encoding one block leaves the other unchanged.

\IfFileExists{pics/observed_reconstruction_ecdf.pdf}{%
\begin{figure*}[!t]
\centering
\includegraphics[width=\textwidth]{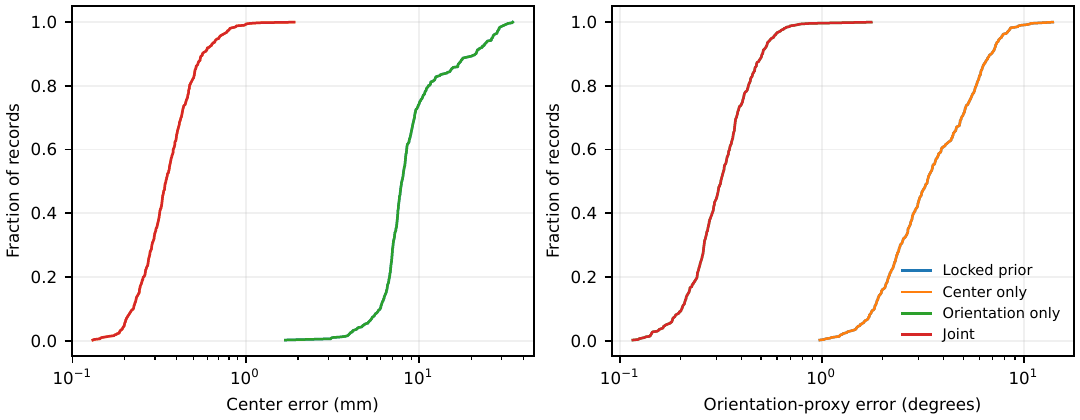}
\caption{\textbf{Per-record reconstruction error distributions.} Empirical cumulative distributions of per-record mean center (left) and orientation-proxy (right) errors over the 507 validation records for the locked prior, center-only, orientation-only, and joint settings.}
\label{fig:supp-reconstruction-ecdf}
\end{figure*}
}{}

\subsection{Withheld-level conditional completion}
\label{sec:supp-completion}
\paragraph{Hidden windows and conditioning.}
We removed contiguous windows of one, three, or five levels from both encoding masks simultaneously. Legal windows contained only levels valid and supported in both blocks. Up to three windows per record and span were sampled without replacement using seed 20261116; all 507 records contributed three windows per span, giving 1,521 windows per span and 4,563 overall. Hidden values were excluded from encoding, and $\mathrm{C7}$ was never scored.

Completion is conditional on the pelvic-frame calibration shared by all methods and used to construct the registered features.

\paragraph{Baselines and comparable coverage.}
We compared four methods: zero-code decoding of each learned block mean, the separate locked prior, nearest-visible-endpoint interpolation, and frozen ridge encoding from the remaining observations. Interpolation was linear for centers and geodesic between orientation frames, using the nearest valid visible level on either side of each hidden level. Missing endpoints were recorded as not applicable, not as zero error or numerical failure. All methods were compared on the same interpolation-eligible level-cells in Table~\ref{tab:completion_extended}. Table~\ref{tab:supp-completion-coverage} reports the eligible and excluded denominators separately; every record contributed at least one interpolation-eligible cell for each span.

\begin{table}[t]
\centering\small
\caption{Completion coverage and full-domain SKEL-X errors. Counts are level-cells per block, not independent subjects; each span includes 507 records and 1,521 windows. Full-domain errors include cells without interpolation endpoints and are case-equal means.}
\label{tab:supp-completion-coverage}
\setlength{\tabcolsep}{3pt}
\begin{tabular}{@{}rrrrrr@{}}
\toprule
& \multicolumn{3}{c}{Level-cells per block} & \multicolumn{2}{c}{Full-domain ours}\\
Span & Total & Common & N/A & mm & deg.\\
\midrule
1 & 1,521 & 1,221 & 300 & 0.844 & 0.792\\
3 & 4,563 & 3,603 & 960 & 1.637 & 1.396\\
5 & 7,605 & 5,510 & 2,095 & 2.615 & 1.920\\
\bottomrule
\end{tabular}
\end{table}

\begin{table}[t]
\centering\small
\caption{Conditional completion on the common interpolation-eligible subset. All methods use the same cells for each span and metric. Center errors are in mm and orientation-proxy errors in degrees; entries are case-equal means. Zero denotes the learned zero-code mean, not the locked prior.}
\label{tab:completion_extended}
\setlength{\tabcolsep}{3pt}
\begin{tabular}{@{}llrrrr@{}}
\toprule
Span & Metric & Zero & Prior & Interp. & Ours\\
\midrule
1 & Center & 7.319 & 9.985 & 4.804 & 0.692\\
1 & Orient. & 3.246 & 3.467 & 1.239 & 0.673\\
3 & Center & 7.537 & 9.962 & 5.793 & 1.376\\
3 & Orient. & 3.017 & 3.210 & 1.606 & 1.085\\
5 & Center & 7.715 & 10.142 & 7.926 & 2.171\\
5 & Orient. & 2.906 & 3.088 & 2.062 & 1.500\\
\bottomrule
\end{tabular}
\end{table}

\paragraph{Aggregation, uncertainty, and results.}
Errors were averaged across scored cells within each record before equal-weight averaging across records. Paired differences against interpolation used only their common valid cells. Percentile bootstrap intervals used 1,000 resamples of records, not windows or level-cells. Window sampling, marginal bootstrap, and paired bootstrap used separate random substreams with the same seed. There were no numerical failures; interpolation N/A counts remain in the attempted denominators.

On the common subset, the five-level center advantage over interpolation was 5.755 mm (95\% CI [5.591, 5.902]), and the orientation-proxy advantage was $0.562^\circ$ ([0.481, 0.641]). These paired contrasts support conditional completion on the evaluated configurations. The five-level errors of 2.171 mm and $1.500^\circ$ are on the common subset; including all hidden cells gives 2.615 mm and $1.920^\circ$. Interpolation has no prediction for endpoint-missing cells, so it is compared only on the common subset.

\subsection{Restricted comparison with native SKEL}
\label{sec:supp-native-model}
\paragraph{Pilot selection and shared observations.}
We compared observed reconstruction with native SKEL~\cite{keller2023skin} in a separate five-case male validation pilot. The frozen validation split contained 52 candidates with male metadata. Candidates were ordered by case identifier, and the first five valid cases were evaluated; selection was not based on improvement. Both methods received the same registered pelvic-local centers, orientation proxies, and scoring masks.

\paragraph{Restricted native fitting.}
The native model optimized 22 parameters: bending, extension, and twist at each of the lumbar and thoracic spine controls; ten native body-shape coefficients; and a six-parameter residual rigid transform. Other pose parameters remained fixed. Pose, shape, and translation were initialized to zero, with the initial rigid alignment obtained by Kabsch alignment of observed centers. Lumbar bending was bounded by $\pm30^\circ$, the other five spine angles by $\pm45^\circ$, and each body coefficient by $\pm3$. The residual rotation norm was bounded by $30^\circ$ and each residual translation component by 100 mm.

Fitting used L-BFGS-B with analytic gradients, a maximum of 300 iterations and 1,500 function evaluations. The objective was mean squared center distance in mm$^2$ plus mean squared orientation-proxy angle in degrees$^2$, with orientation weight $1\,(\mathrm{mm}/\mathrm{degree})^2$. The comparator encoded the frozen center and orientation blocks on the same observed masks using the ridge settings in Section~\ref{sec:supp-reconstruction}. Neither method withheld the scored observations.

\begin{table}[t]
\centering\small
\caption{Restricted native SKEL pilot. C1--C5 follow the fixed selection order; $n$ is the number of scored levels in each block. Entries are within-case mean errors; the final row weights cases equally. Orientation is a registered proxy.}
\label{tab:supp-native-pilot}
\setlength{\tabcolsep}{3pt}
\begin{tabular}{@{}lrrrr@{}}
\toprule
& \multicolumn{2}{c}{Center (mm)} & \multicolumn{2}{c}{Orientation (deg.)}\\
Case ($n$) & Native & Ours & Native & Ours\\
\midrule
C1 (17) & 1.526 & 0.256 & 1.218 & 0.342\\
C2 (11) & 1.206 & 0.475 & 0.727 & 0.241\\
C3 (11) & 0.682 & 0.367 & 0.911 & 0.246\\
C4 (17) & 2.316 & 0.450 & 1.490 & 0.290\\
C5 (17) & 1.496 & 0.518 & 1.385 & 0.339\\
\midrule
Mean & 1.445 & 0.413 & 1.146 & 0.292\\
\bottomrule
\end{tabular}
\end{table}

\paragraph{Results and scope.}
All five native fits converged. The learned model had lower center and orientation-proxy error in each case (Table~\ref{tab:supp-native-pilot}). The pilot is separate from the CT registration experiments in Section~\ref{sec:supp-registration-experiments}.

\begin{figure*}[t]
\centering
\includegraphics[width=\textwidth]{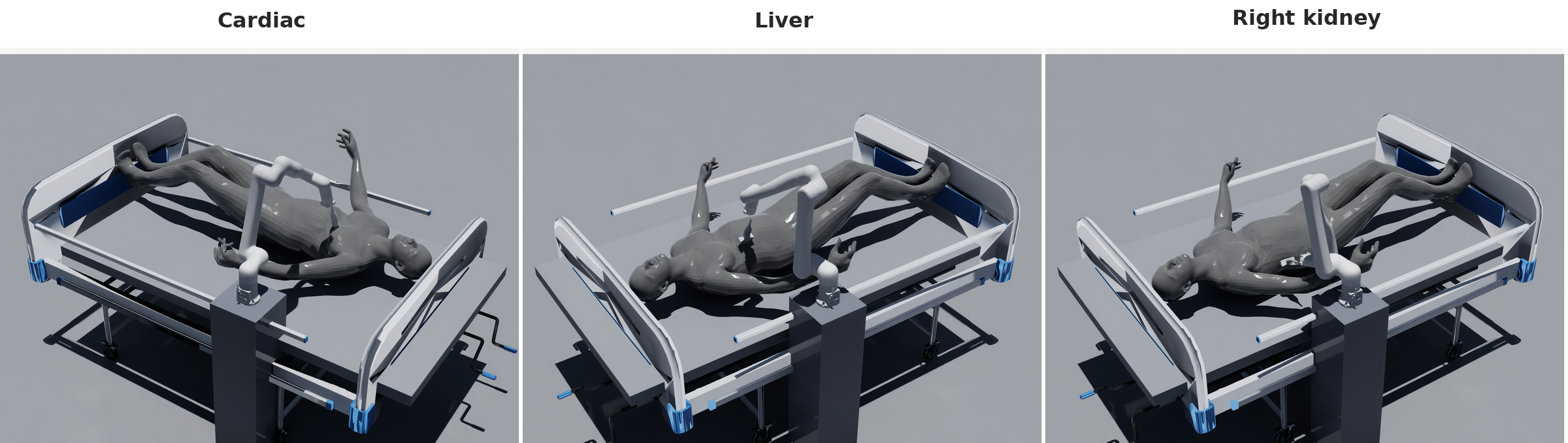}\\[12pt]
\includegraphics[width=0.88\textwidth]{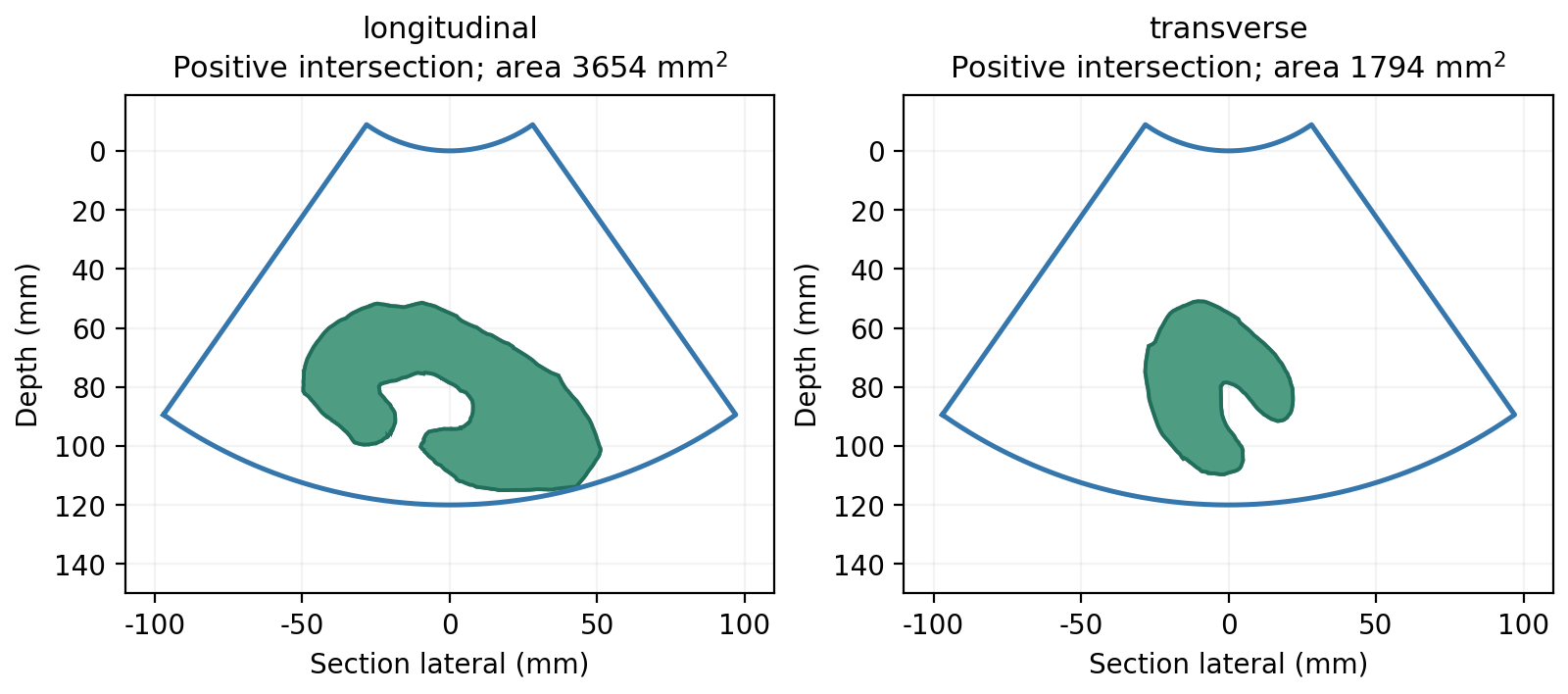}
\caption{\textbf{Virtual targeting platform and section geometry.} Top: simulated clinical scene with the RealMan RML63-6F manipulator, Orbbec Gemini 335L RGB-D camera, and hospital bed, shown with planned probe poses for the cardiac, liver, and right-kidney targets; this is a platform overview, not an execution record of the evaluated placements. Bottom: longitudinal and transverse finite sectors for one right-kidney centroid placement of the whole-body-CT condition (\texttt{QUADRA\_HC} volunteer 006). The finite field of view is outlined in blue, and the sector--kidney intersection is filled green; here the reference kidney section lies fully inside both sectors.}
\label{fig:supp-virtual-sections}
\end{figure*}

\section{Downstream protocols}
\label{sec:supp-downstream}
\subsection{Scoliosis-related classification}
We classified low versus high T2--L5 centerline deviation in an exploratory AbdomenAtlas subset. Geometric proxy labels used scores $\leq1.0\%$ and $\geq2.5\%$, respectively; intermediate scores and cases failing quality or fit-availability checks were excluded. A label-stratified split (seed 20261116) assigned 237 of 338 cases to training (137 low, 100 high) and 101 to testing (58 low, 43 high).

The 125 input features comprised 10 body-shape, 43 non-root pose, four regional-scale, 17 length-residual, 34 bending, and 17 twist parameters; global orientation was excluded. Standardization and PCA were fitted only on low-deviation training cases, retaining 36 components to exceed 95\% cumulative explained variance. Both training classes were projected into this basis for $L_2$-regularized logistic regression (regularization coefficient 1, unpenalized intercept, L-BFGS-B, high-deviation probability threshold 0.5). No test cases were used to fit preprocessing or classifier parameters.

The internal test correctly classified 31/43 high-deviation and 49/58 low-deviation cases: 79.2\% accuracy, 72.1\% sensitivity, 84.5\% specificity, 0.814 area under the ROC curve (AUROC), and 0.777 average precision. This single-split proxy-label evaluation does not establish clinical scoliosis diagnosis or Cobb-angle accuracy.

\subsection{Robotic ultrasound targeting}
We evaluate virtual ultrasound targeting of the right kidney. Our prior organ-estimation framework predicts the kidney center from body-surface geometry, and the planned probe pose aims the central beam at this center. The two training-data conditions share the base network, feature pipeline, training schedule, and scanning protocol. The whole-body-CT condition uses only the $n{=}30$ prior cohort~\cite{selfridge2023healthy}, of which 26 cases carry right-kidney annotations. The AnaForge condition adds the right-kidney AnaForge records that pass organ-specific quality gates, 1{,}018 in total (571 in the male split, 447 in the female split), drawn from the training and previously held-out records; the AnaForge validation and reserved test records are not used. These models additionally fit a residual center correction, with separate male and female models.

We evaluate on 48 healthy volunteers (25 female, 23 male) from the unseen PET/CT dataset \texttt{QUADRA\_HC}~\cite{gutschmayer2025whole}, none of whom appear in AnaForge, using CT-derived ground-truth right-kidney meshes. Each volunteer contributes four navigation targets (upper pole, lower pole, renal hilum, and centroid), for a total of $N=192$ placements. Probe geometry follows our ROS~2/Isaac Sim robotic ultrasound platform, which replicates the physical setup with a RealMan RML63-6F manipulator, an Orbbec Gemini 335L RGB-D camera, and a hospital bed (Figure~\ref{fig:supp-virtual-sections}, top). At each placement, a curvilinear probe (60-mm aperture, $70^\circ$ field angle, 120-mm depth) defines two orthogonal fan sectors about the central beam, one longitudinal and one transverse. A view hits the kidney when its sector intersects the ground-truth mesh with positive area (Figure~\ref{fig:supp-virtual-sections}, bottom). Kidney shape and orientation are identical across conditions, so only the predicted center differs. With $I_i^{\mathrm{long}},I_i^{\mathrm{trans}}\in\{0,1\}$ indicating misses in the two views of placement $i$, the coverage error rate $\mathrm{CER}=\frac{1}{N}\sum_{i=1}^{N} I_i^{\mathrm{long}} I_i^{\mathrm{trans}}$ counts a placement as an error only when both views miss. CER decreases from $4/192$ ($2.1\%$) under the whole-body-CT condition to $3/192$ ($1.6\%$) with AnaForge, a difference of one placement. The evaluation is offline and geometric: it scores planned probe poses with finite fan sectors, without robot execution, acoustic simulation, or real ultrasound imaging.

\section{Reproducibility and Future Work}
\label{sec:supp-reproducibility}
\paragraph{Open release.}
Upon publication, we will release to the community at \url{https://github.com/MiliLab/SKELX} the SKEL-X model (parameters, templates, and binding resources), the registration and evaluation code, and the AnaForge dataset of thousands paired skin-skeleton records with their train/validation/test splits, observability masks, and quality-gate annotations. The release will include documented dependencies, evaluation entry points, and the checksums and manifests needed to reproduce the reported results, and will follow the licenses and data-use terms of the source CT datasets. The splits, marker admission, initialization, and numerical settings are specified in the preceding sections.

\paragraph{Planned extensions.}
We plan to extend SKEL-X in four directions: learning vertebral shape from CT rather than inheriting SKEL's bone geometry; covering regions beyond the C7--L5 range; registering finer anatomy, such as individual organs, jointly with the skin and skeleton, building on the kidney-targeting setting of Sec.~\ref{sec:supp-downstream}; and adapting the registration pipeline to other modalities such as MRI. Because model-space targets derive from registration and the Skin marker metric uses a prior reference, we also plan validation against independently annotated vertebral centers, frames, and surface landmarks, together with more severe anatomical variation, broader identity and pose coverage with contact evaluation, clinically annotated classification cohorts, and prospective physical ultrasound scanning.

\end{document}